\documentclass[10pt,letterpaper]{article}
\usepackage[T1]{fontenc}
\usepackage{times}
\usepackage[textwidth=6.25in,textheight=9in,centering]{geometry}
\usepackage[authoryear,round]{natbib}
\usepackage{titlesec}
\titleformat{\section}{\large\bfseries}{\thesection}{0.7em}{}
\titleformat{\subsection}{\normalsize\bfseries}{\thesubsection}{0.7em}{}
\titleformat{\subsubsection}{\normalsize\bfseries}{\thesubsubsection}{0.7em}{}
\titlespacing*{\section}{0pt}{2.1ex plus .5ex minus .2ex}{1ex}
\titlespacing*{\subsection}{0pt}{1.8ex plus .4ex minus .2ex}{.8ex}
\titlespacing*{\subsubsection}{0pt}{1.6ex plus .3ex minus .2ex}{.7ex}
\usepackage{amsmath,amssymb,booktabs,multirow,array,graphicx,pifont}
\usepackage{fontawesome5,float,placeins,xcolor,needspace}
\usepackage{caption}
\DeclareMathSizes{8.5}{8}{6}{5}
\usepackage{microtype,enumitem}
\usepackage[unicode,hidelinks]{hyperref}
\usepackage{xurl}
\newcommand{\MiDATableFont}{\fontsize{8.5}{10.4}\selectfont}
\setlist{leftmargin=1.6em,itemsep=2pt,parsep=0pt,topsep=3pt}
\titlespacing*{\paragraph}{0pt}{1.0ex plus .2ex minus .1ex}{.55em}
\newcommand{\bench}{\mbox{MiDA-Bench}}
\newcommand{\mater}{\textnormal{\textsc{MATER}}}
\newcommand{\standingmission}{Monitor incoming disaster observations, identify impacts that warrant assessment, and proactively provide evidence-grounded findings and actionable response recommendations through appropriate tool use.}

\title{From Queries to Missions:\\Learning When and What to Assess in Disaster Agents}
\newcommand{\profile}[3]{\href{https://openreview.net/profile?id=~#1}{#2}\textsuperscript{#3}}
\author{%
\profile{Jianlong_He1}{Jianlong He}{1}\quad
\profile{Chuanming_zhu1}{Chuanming Zhu}{1}\quad
\profile{Liang_Liao3}{Liang Liao}{2}\quad
\profile{Jing_Xiao6}{Jing Xiao}{1}\quad
\profile{Yue_Zhou4}{Yue Zhou}{3}\quad
\profile{Chaofeng_Chen1}{Chaofeng Chen}{1,4,*}\\[5pt]
\normalfont\textsuperscript{1}School of Artificial Intelligence, Wuhan University\\[2pt]
\normalfont\textsuperscript{2}Hangzhou Institute of Technology, Xidian University\\[2pt]
\normalfont\textsuperscript{3}School of Geospatial Artificial Intelligence, East China Normal University\\[2pt]
\normalfont\textsuperscript{4}Institute for Math and AI, Wuhan
}
\date{}
\makeatletter
\renewcommand{\maketitle}{%
  \noindent\raisebox{17pt}[0pt][0pt]{\vbox{%
    \hbox to\textwidth{\includegraphics[height=23pt]{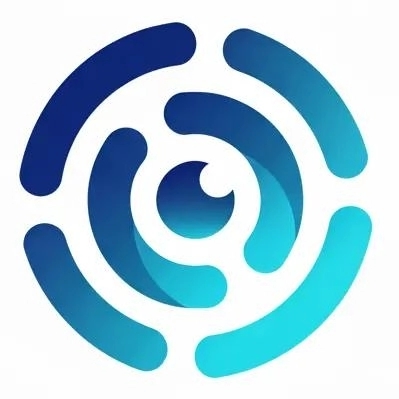}\hspace{4pt}%
      \raisebox{7pt}{\fontfamily{phv}\fontsize{10.5}{12}\selectfont\bfseries MindVision Lab}\hspace{14pt}%
      \includegraphics[trim=85bp 0bp 0bp 0bp,clip,height=23pt]{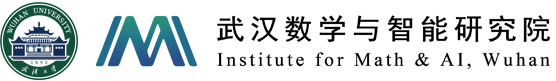}\hfill
      \includegraphics[height=23pt]{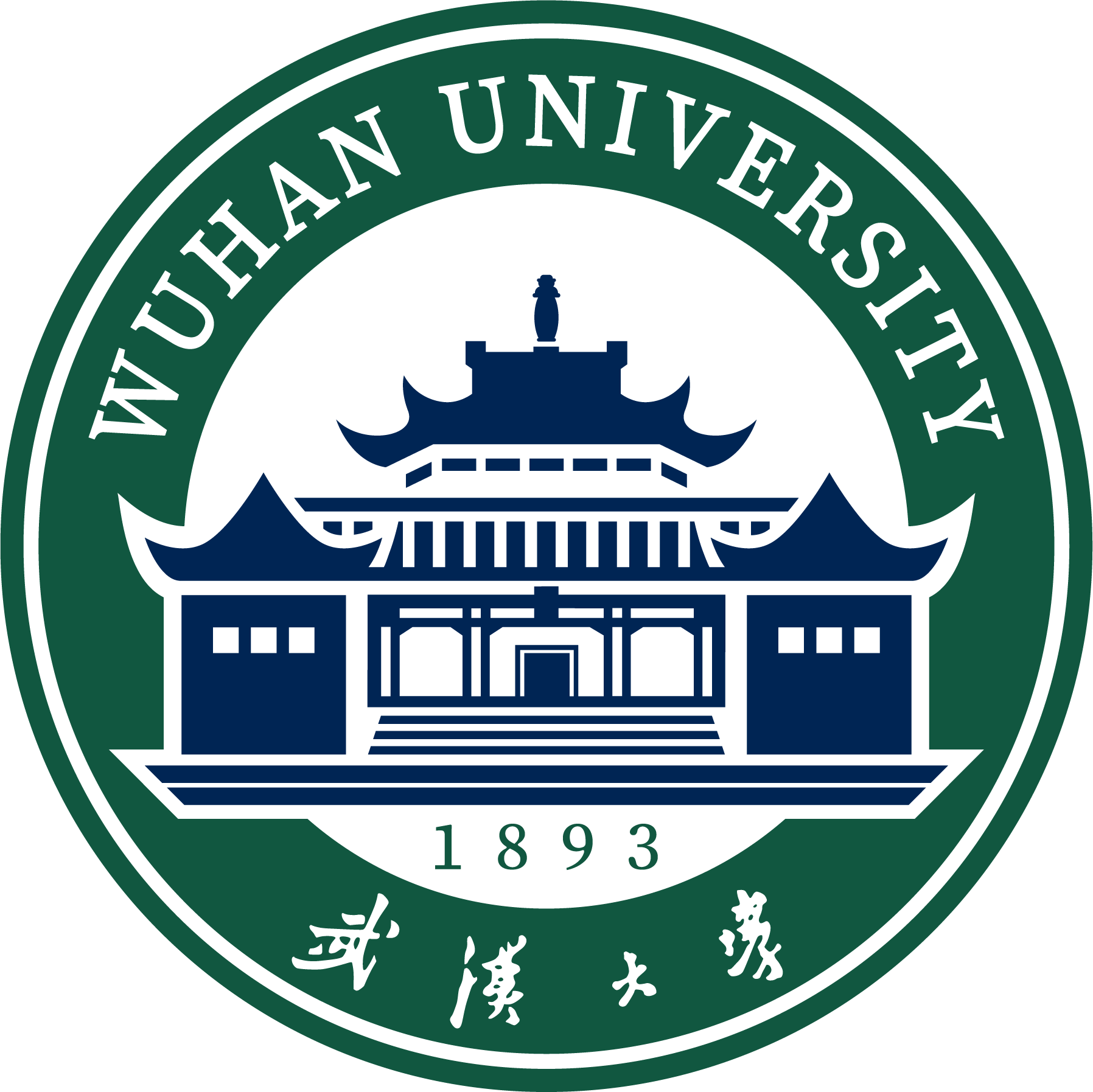}\hspace{8pt}%
      \includegraphics[height=23pt]{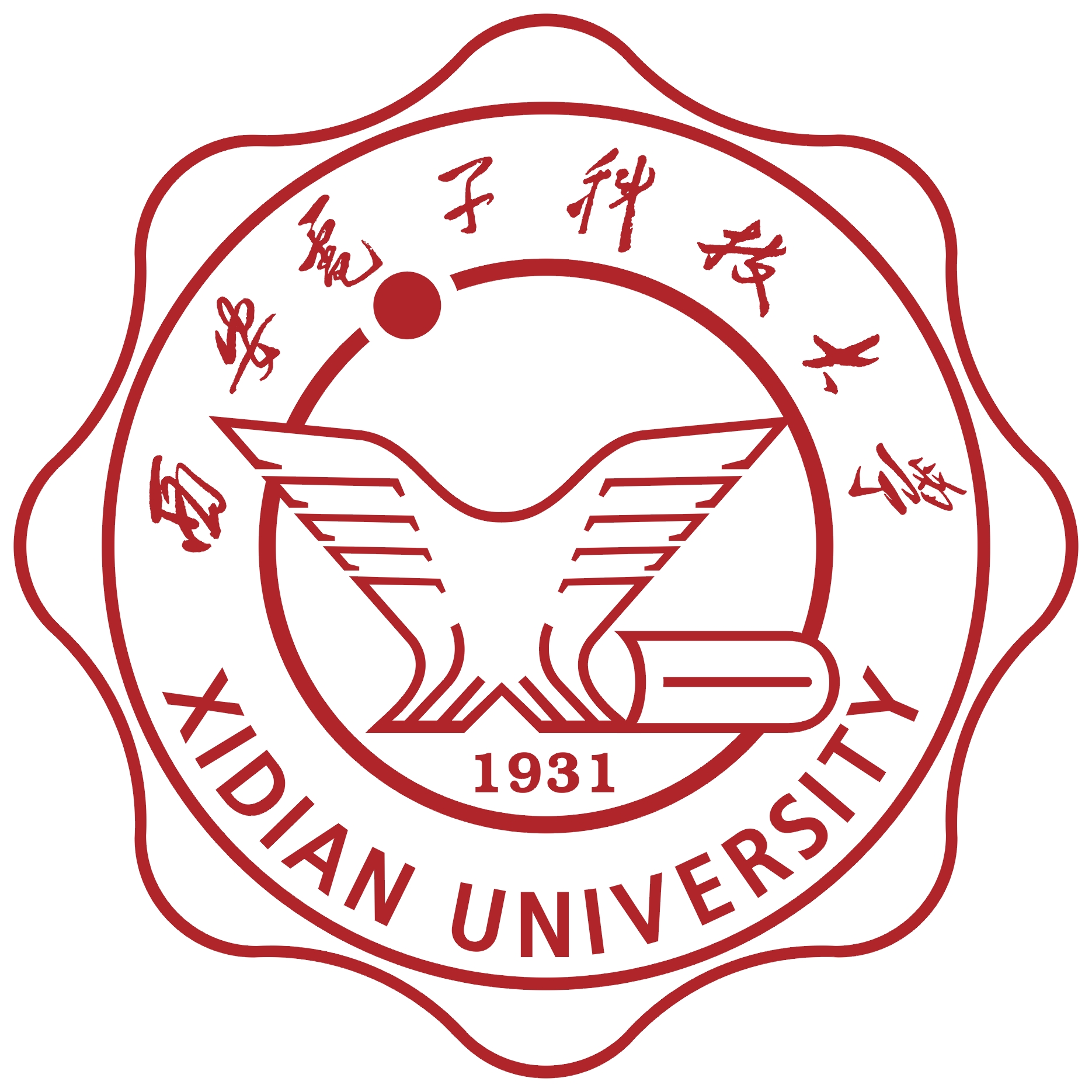}\hspace{8pt}%
      \includegraphics[height=23pt]{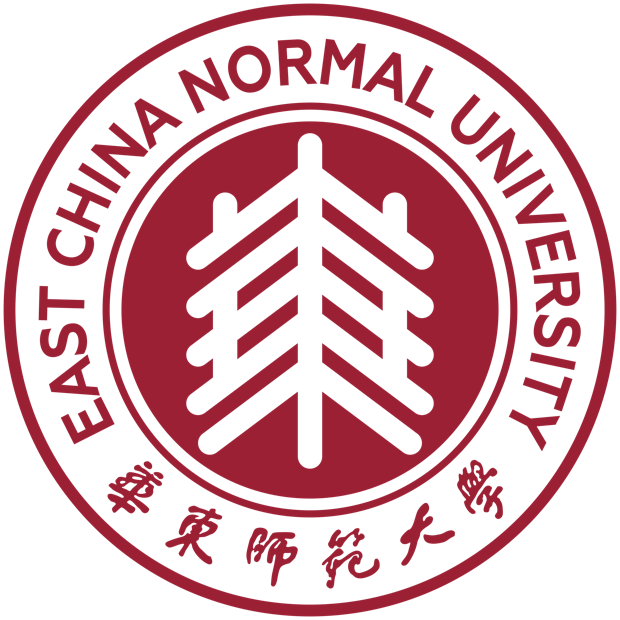}}%
    \vskip3pt{\color{black!40}\hrule height 0.4pt}%
  }}\par\vspace{-\baselineskip}
  \begin{center}
    {\fontsize{19}{22}\selectfont\bfseries\@title\par}
    \vspace{10pt}
    {\fontsize{10}{13}\selectfont\@author\par}
    \vspace{7pt}
    {\small
      \faGithub\enspace\textbf{GitHub:} \href{https://github.com/MindVision-AI/MiDA-Bench-MATER}{\textcolor{blue!70!black}{\nolinkurl{https://github.com/MindVision-AI/MiDA-Bench-MATER}}}\\[2pt]
      \faGlobe\enspace\textbf{Project Page:} \href{https://elaxegan.github.io/mida-bench/}{\textcolor{blue!70!black}{\nolinkurl{https://elaxegan.github.io/mida-bench/}}}\par}
  \end{center}
  \vspace{2pt}
}
\makeatother
\hypersetup{
  pdftitle={From Queries to Missions: Learning When and What to Assess in Disaster Agents},
  pdfauthor={Jianlong He; Chuanming Zhu; Liang Liao; Jing Xiao; Yue Zhou; Chaofeng Chen},
  pdfsubject={Research preprint}
}

\begin{document}
\maketitle
\begingroup
\renewcommand{\thefootnote}{\fnsymbol{footnote}}
\footnotetext[1]{Corresponding author.}
\endgroup

\begin{abstract}
Existing geospatial-agent benchmarks largely evaluate how agents solve expert-specified problems. Yet the query has already determined which disaster impact warrants investigation. This leaves an upstream capability largely untested: whether an agent can identify assessments worth initiating when new observations arrive without a task-specific request. We formalize mission-driven disaster assessment, in which an agent selects a possibly empty set of assessments under a standing mission before gathering evidence and reporting findings. We introduce \bench{}, a benchmark covering six assessment types, 1,359 training scenes, and 500 evaluation scenes. It provides expert-verified initiation labels, replayable geospatial tools, and stage-wise evaluation of assessment selection, evidence acquisition, and evidence-supported reporting. Experiments on 13 general-purpose models reveal substantial challenges, with the strongest achieving 45.51\% strict supported completion. We additionally present \mater{}, a decision-first reference agent that achieves 88.09\% selection micro-F1 and 65.97\% strict supported completion. By extending evaluation beyond predefined problems to autonomous assessment initiation and completion, \bench{} provides a foundation for developing geospatial agents that support timely, evidence-grounded disaster response.
\end{abstract}

\section{Introduction}
\label{sec:introduction}

Geospatial-agent benchmarks typically begin with expert-specified assessments, such as evaluating building damage in a region, estimating flood exposure along a road, or summarizing a particular hazard~\citep{shabbir2025thinkgeo,shabbir2026openearthagent}. This setting has enabled the evaluation of multimodal geospatial reasoning~\citep{xiao2026geomm} and multi-step tool use~\citep{krechetova2025geobenchx,yu2026geoagentbench}. Yet an expert query provides more than a desired output: it identifies the impact to investigate and often its spatial scope before the agent begins. Existing benchmarks therefore measure how agents carry out assigned assessments, but leave a preceding decision largely untested: which assessments should an agent initiate when new observations arrive without a task-specific request?

This decision is particularly important in disaster monitoring. Satellite and aerial observations support assessments of building damage, flooding, and other disaster impacts~\citep{tellman2021floodexposure,joyce2009hazards,plank2014damage}. A single set of pre- and post-event images may reveal multiple consequences of the same disaster, such as flood extent and roads exposed to inundation~\citep{wang2025disasterm3,wang2026dora,hansch2022spacenet8}. Under a standing mission to monitor impacts and support response, an agent cannot rely on users to request each relevant assessment. Instead, it must determine whether the observations warrant initiating one, several, or no assessments.

\begin{figure}[!tbp]
\centering
\includegraphics[width=.55\linewidth]{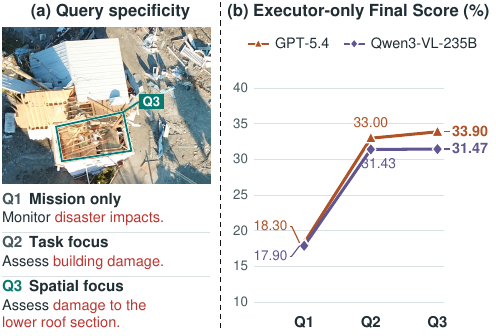}
\caption{\textbf{Effect of query specificity on assessment performance.}
(a) Example queries: mission only (Q1), task focus (Q2), and spatial focus (Q3, including reference-informed hints).
(b) Executor-only Final scores (\%) with fixed observations, mission, and tools.}
\label{fig:query_information}
\end{figure}

Figure~\ref{fig:query_information} illustrates the importance of information supplied by expert queries. With observations, mission, and tools held fixed, specifying a task focus improves assessment completion for both models. This result shows that identifying what to investigate can materially affect performance, even without changing the available evidence or tools. In mission-driven monitoring, the agent must instead make this choice from the observations themselves.

\begin{figure}[!htbp]
\centering
\includegraphics[width=\linewidth,trim=10 50 2 6,clip]{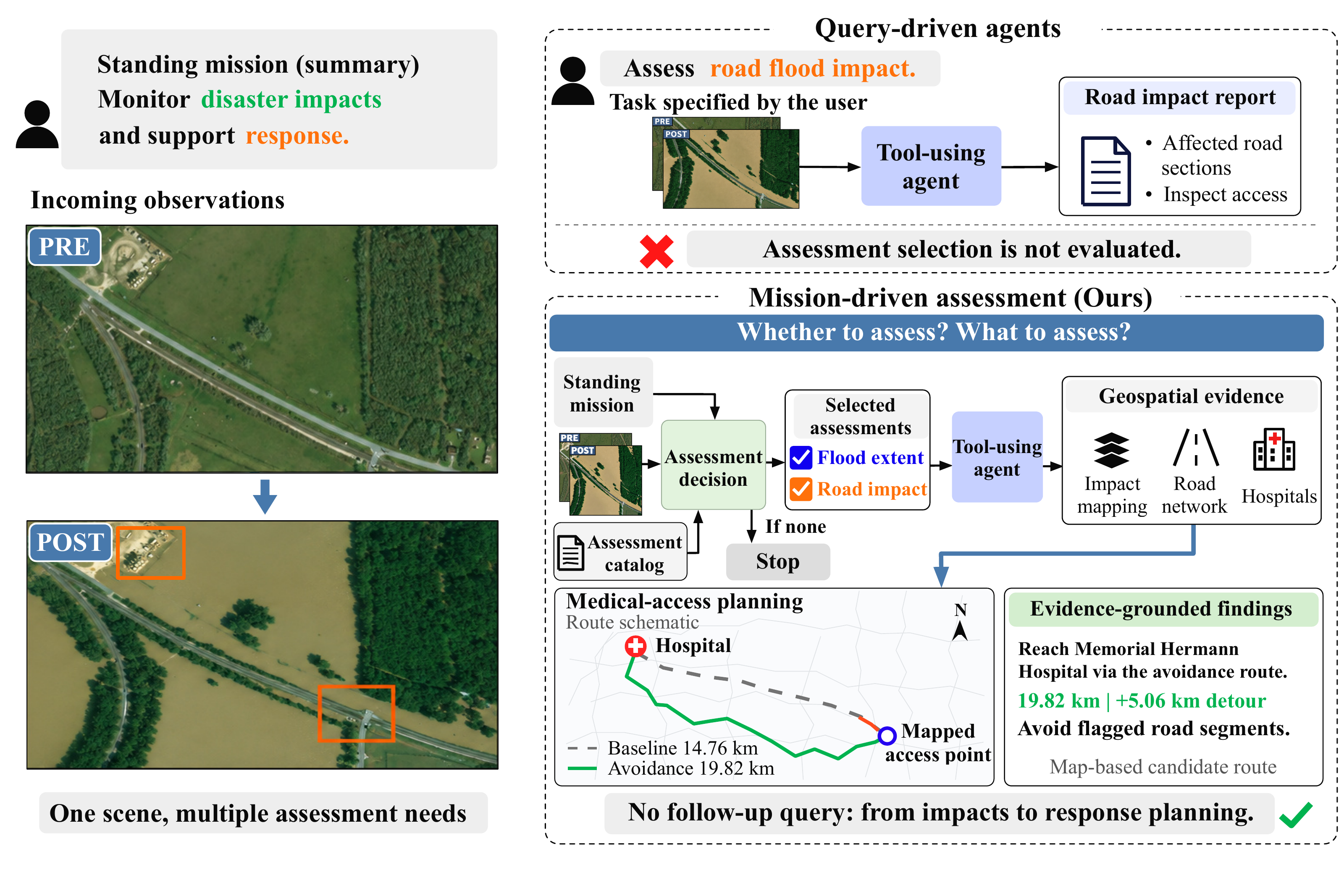}
\caption{\textbf{From query-driven execution to mission-driven assessment.} Given the same pre- and post-event observations, a query-driven agent addresses a user-specified road-impact request, leaving assessment selection untested (top). Under a standing mission, the agent selects flood extent and road impact, gathers geospatial evidence, and produces supported findings and a candidate hospital-access detour without a follow-up query (bottom). If no assessment is warranted, the workflow stops before tool execution.}
\label{fig:motivation}
\end{figure}

\Needspace{5\baselineskip}
We formulate this setting as mission-driven disaster assessment. Rather than starting from an expert-specified question, the agent receives a standing mission, incoming observations and their temporal and spatial metadata, a predefined catalog of assessment types, and access to geospatial tools. It must first select a possibly empty set of assessments to initiate; only then does it gather evidence and report what that evidence supports. Figure~\ref{fig:motivation} contrasts the two starting points on the same flood observations. A query-driven agent is asked to assess road impact, whereas a mission-driven agent can initiate both flood-extent and road-impact assessments and use their evidence, alongside road and facility context, to support a candidate response recommendation. When no assessment is warranted, it stops without launching an investigation.

Making assessment initiation an explicit decision also changes what a benchmark must measure. Correctly selecting an assessment does not ensure its completion: the agent may retrieve insufficient evidence, omit a selected assessment, or report claims beyond what its tools establish. Search-agent evaluation has examined evidence retrieval and its faithful use~\citep{song2025demystifying,chen2026browsecomp}, while visual tool-use research has emphasized grounding conclusions in available evidence~\citep{hou2026codev,li2026vieb}. Mission-driven assessment additionally requires a reference for the decision made before retrieval. Scene-level labels indicate which assessments warrant initiation, while judgments grounded in returned tool evidence determine which findings are supported. Together, they make it possible to evaluate selection, evidence acquisition, and reporting as distinct stages of one agent workflow.

We introduce \bench{} (\textbf{Mi}ssion-driven \textbf{D}isaster \textbf{A}ssessment Benchmark) to evaluate this workflow. It covers six assessment types, combines expert-verified initiation labels with a replayable geospatial tool environment, and measures both assessment selection and evidence-supported completion. The benchmark contains 1,359 training scenes and a 500-scene evaluation set. To provide a supervised reference for this setting, we develop \mater{} (\textbf{M}ission-\textbf{A}ware \textbf{T}riggering and \textbf{E}vidence-grounded \textbf{R}easoning), a decision-first agent designed for time-sensitive disaster assessment. Its structured multimodal selector determines which of the six assessment types to initiate in a single forward pass, enabling rapid decision-making. A generative tool-use policy then investigates the selected assessments and produces evidence-grounded findings.

\Needspace{5\baselineskip}
Experiments on 13 general-purpose models show that mission-driven assessment remains challenging, with the best-performing model attaining 45.51\% strict supported completion. In comparison, \mater{} achieves 88.09\% micro-F1 in assessment selection and 65.97\% strict supported completion, outperforming the strongest comparator by 20.46 percentage points on the latter metric. Ablation studies on selector–executor components and query information further investigate the contributions of assessment selection and evidence-grounded execution.

\Needspace{6\baselineskip}
Our contributions are threefold:
\begin{itemize}
    \item We formulate mission-driven disaster assessment, making the decision of whether and what to assess an explicit, possibly empty multi-label choice from observations.
    
    \item We introduce \bench{} with expert-verified initiation labels, replayable geospatial tools, and stage-wise evaluation of evidence-supported completion.

    \item We propose \mater{}, a decision-first agent that learns when and what to assess through structured multimodal decisions and performs evidence-grounded execution with geospatial tools. We evaluate it against general-purpose models and through selector--executor ablations.

\end{itemize}

\section{\bench{}: Benchmark Design}
\label{sec:benchmark}

\subsection{From Queries to Assessment Decisions}
\label{sec:formulation}
In query-driven evaluation, an agent receives a task-specific query $q_i$ that identifies the assessment target before selecting tools to answer it. \bench{} moves the starting point to the arrival of new observations under a standing mission. For scene $i$, the agent receives a mission $m_i$, observations $o_i$, metadata $s_i$ describing their time, spatial footprint, and single-, paired-, or multi-temporal format, a predefined catalog of assessment types $\mathcal K$, and a set of available tools $\mathcal U$. The mission specifies continuing priorities, while the catalog defines the possible assessments; neither determines which assessments are warranted in the current scene.

The agent first selects a possibly empty subset of assessments:
\begin{equation}
\widehat{\mathcal K}_i=\pi_{\mathrm{sel}}(m_i,o_i,s_i,\mathcal K),\qquad
 g_i=\mathbf{1}[|\widehat{\mathcal K}_i|>0].
\label{eq:trigger}
\end{equation}
The binary decision $g_i$ indicates whether to initiate an assessment. When $g_i=0$, the workflow stops without tool execution. Otherwise, an executor selects tool calls or a final response conditioned on the selected assessments and interaction history $H_i^t$:
\begin{equation}
a_i^t\sim\pi_{\mathrm{exec}}(\cdot\mid m_i,o_i,s_i,\widehat{\mathcal K}_i,\mathcal U,H_i^t).
\label{eq:policy}
\end{equation}
Assessment selection determines what to investigate, while the evidence gathered through tools determines what can be reported. The executor may encounter related evidence beyond the selected assessments, but strict end-to-end completion requires the reference-positive assessment to have been selected.

\paragraph{Scene-derived assessment labels.}
Each scene receives six binary assessment-initiation labels
$y_{ik}\in\{0,1\}$ based on predefined criteria.
Native annotations provide initial labels only for supported
categories and footprints; others remain unknown rather than
negative. Remote-sensing experts independently assess all
six categories, with VLM judgments serving only as auxiliary
references, followed by expert verification of all
1,859 scenes.
Labels indicate whether visible evidence warrants assessment,
not confirmed disaster impact
(Suppl.~Sec.~\ref{app:accounting}).
All scenes share the same standing mission $m_i=m$ for
selection and execution, with module-specific output and
tool-use instructions (Suppl.~Sec.~\ref{app:mission}).

\begin{figure}[!t]
\centering
\includegraphics[width=.625\linewidth]{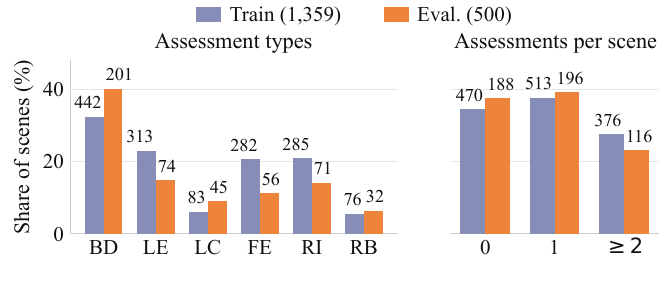}
\caption{\textbf{Assessment distribution in \bench{}.}
Positive assessment frequencies by type (left) and the number of warranted assessments per scene (right). Bars show scene percentages, with counts annotated above. BD: building damage; LE: current landslide extent; LC: landslide-related change; FE: flood extent; RI: road impact; RB: local road blockage.}
\label{fig:assessment_distribution}
\end{figure}

\subsection{Data Sources and Assessment Catalog}
\label{sec:data}
\bench{} draws on eight remote-sensing datasets: xBD~\citep{gupta2019xbd}, BRIGHT~\citep{chen2025bright}, CRASAR-U-DROIDs~\citep{manzini2024crasar}, Landslide4Sense~\citep{ghorbanzadeh2022landslide}, GVLM-CD~\citep{zhang2023gvlm}, DisasterM3~\citep{wang2025disasterm3}, FloodNet~\citep{rahnemoonfar2021floodnet}, and RescueNet~\citep{rahnemoonfar2023rescuenet}. We additionally include dated Sentinel-2 sequences. Together, these sources provide single current images, pre/post image pairs, and multi-temporal image sequences, with available temporal and spatial-footprint metadata. Additional dataset statistics, partitioning strategies, and label construction details are provided in Suppl.~Sec.~\ref{app:accounting}.

\begin{figure}[!t]
\centering
\includegraphics[width=0.99\textwidth]{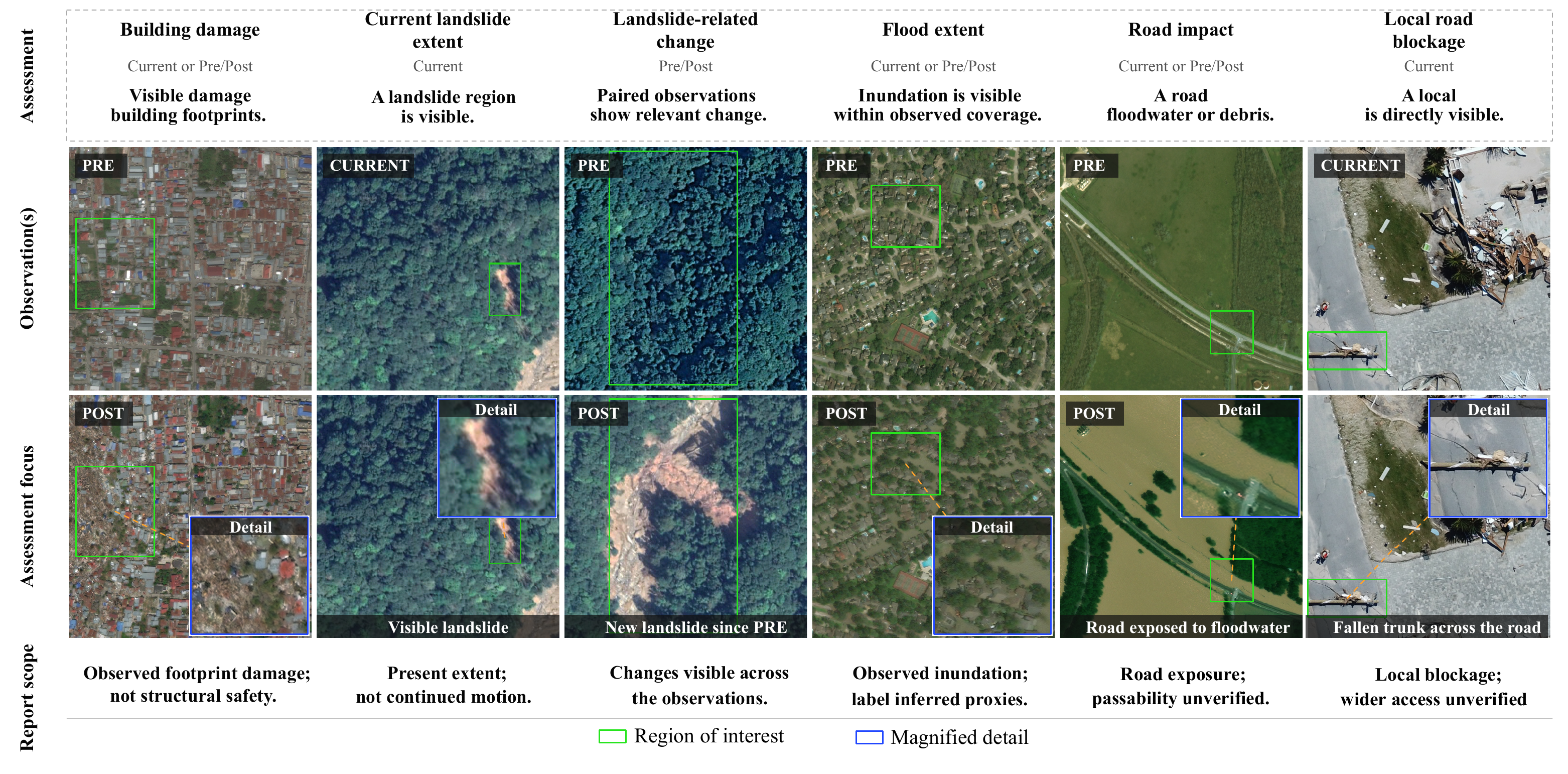}
\caption{Assessment types and evidence requirements in MiDA-Bench. Each column presents the initiation condition (top), representative observations and highlighted evidence (middle), and evidence-supported reporting scope (bottom). Green boxes mark regions of interest, while blue boxes show magnified details. For paired observations, green boxes indicate corresponding regions across PRE and POST images. Examples are drawn from different scenes.}

\label{fig:assessment_catalog}
\end{figure}

\paragraph{Assessment catalog.}
The benchmark defines six assessment types: building damage, current landslide extent, landslide-related change, flood extent, road impact, and local road blockage. Figure~\ref{fig:assessment_catalog} illustrates the observation requirements and reporting scope of each type. Initiation criteria specify which visual and temporal cues warrant an assessment, while reporting criteria delimit the claims supported by the available evidence. For example, a current image may establish the presence of a landslide, whereas landslide-related change requires temporal comparison. Similarly, road--water overlap supports a claim of flood exposure but does not establish road impassability. These distinctions link assessment initiation to evidence-grounded reporting.

\begin{samepage}
Figure~\ref{fig:assessment_distribution} illustrates the distribution of assessment types and the number of warranted assessments per scene. Among the 500 evaluation scenes, 188 require no assessment, 196 require a single assessment, and 116 require multiple assessments. This distribution captures both no-action decisions and multi-label assessment selection. Detailed dataset statistics and construction procedures are provided in Suppl.~Sec.~\ref{app:accounting}.
\end{samepage}

\subsection{Task References and Execution Trajectories}
\label{sec:construction}

For each scene, we derive assessment-initiation references
from native annotations and expert-verified judgments under
the predefined criteria, and associate the scene with
tool-accessible evidence.
The references identify which assessments are warranted,
while the retrieved evidence supports the findings an agent
can report. This distinction allows assessment selection
and evidence-grounded reporting to be evaluated separately.

To support tool-based execution, we collect 1,099 replayable
teacher demonstrations containing 2,017 tool calls,
including 167 multi-assessment episodes.
These trajectories are linked to the 889 positive training
scenes and provide supervision for evidence acquisition
and evidence-grounded reporting.
Detailed construction procedures and trajectory statistics
are provided in Suppl.~Sec.~\ref{app:accounting}.

\subsection{Replayable Tool Environment}
\label{sec:tools}

We construct a replayable environment with 14 typed
tool interfaces, comprising five readers for recorded
specialist outputs, four interfaces for evidence and
context retrieval, and five geospatial computation
operations (Suppl.~Sec.~\ref{app:tools}).
Specialist predictions are retrieved from fixed
records, while geographic information system (GIS) operations compute over
scene-specific evidence.
The environment also supports temporal analysis
and response planning when the required evidence
is available.

Each episode fixes the observations, evidence
cutoffs, tool specifications, interaction budget,
and environment version.
The runtime validates tool arguments, scene
bindings, units, and evidence references.
This design enables consistent replay of tool-use
trajectories and comparison of evidence-grounded
assessment execution across agents.

\section{\mater{}: A Decision-First Disaster Agent}
\label{sec:agent}
\begin{figure}[!htbp]
\centering
\includegraphics[width=\linewidth,trim=31 25 33 57,clip]{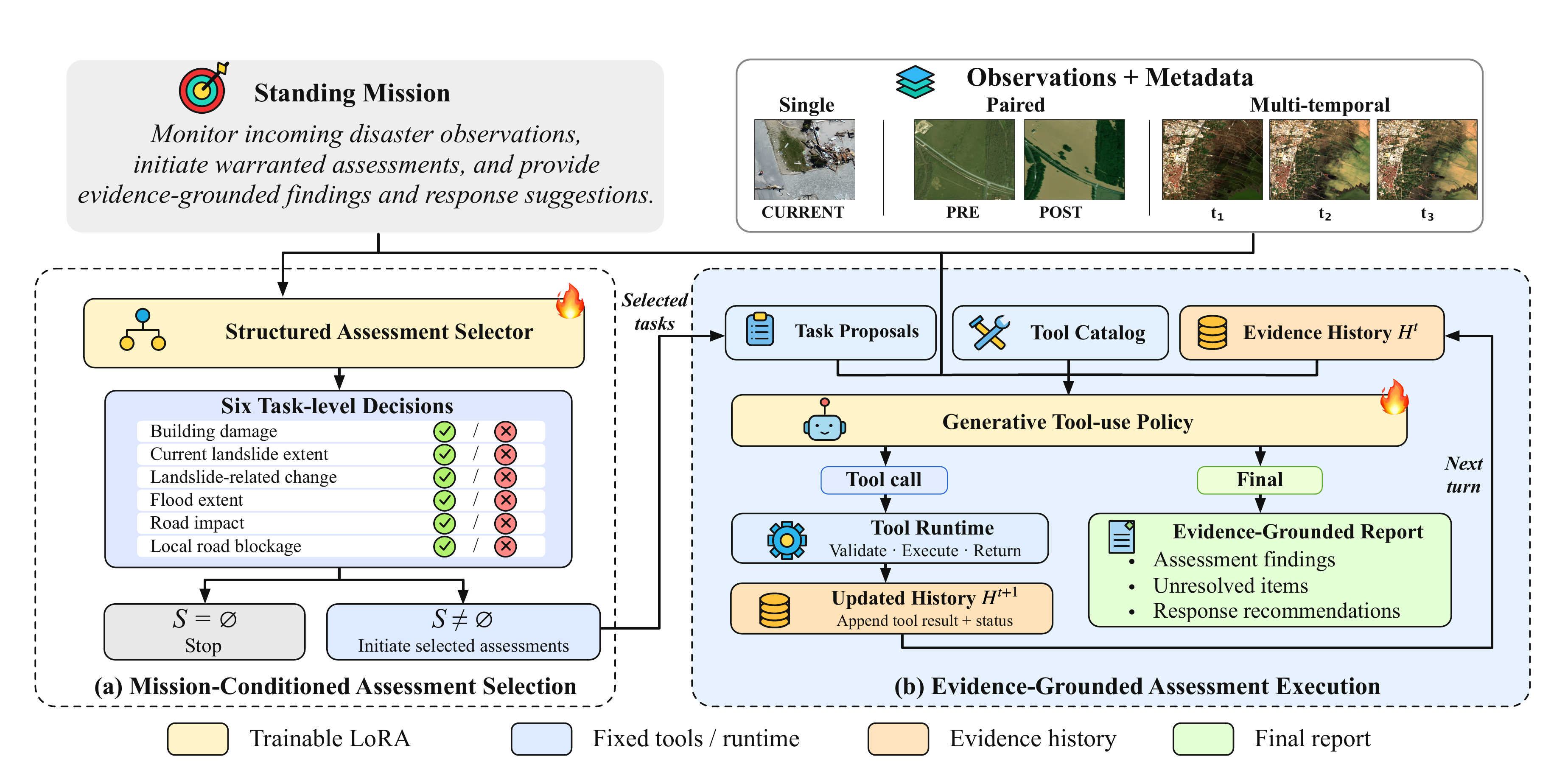}
\caption{\textbf{MATER: mission-conditioned selection and evidence-grounded execution.} (a) Given the standing mission, observations, spatiotemporal metadata, and assessment catalog, a multimodal selector scores six binary decisions in one shared pass. An empty selection terminates the episode; otherwise, the selected set $S$ conditions execution. (b) Conditioned on $S$ and the same mission, a generative policy selects tool calls or \textsc{Final} using the available tools and evidence history. Tool returns update $H^{t+1}$; \textsc{Final} reports supported findings, unresolved items, and response suggestions where warranted.}
\label{fig:mater}
\end{figure}

Unlike query-driven workflows in which an expert specifies the assessment target, \mater{} first determines which assessments, if any, are warranted by new observations under a standing mission. A structured multimodal selector predicts a possibly empty assessment set, which conditions a generative tool-use executor for evidence acquisition and reporting (Figure~\ref{fig:mater}).

\Needspace{8\baselineskip}
\subsection{Mission-Conditioned Task Selector}
\label{sec:selector}
\paragraph{Structured assessment initiation.}
The selector treats each catalog entry as a binary decision: whether the available observations warrant initiating that assessment under the standing mission. Inspired by the typed-decision perspective of Jev~\citep{typesafe2026jev}, we express assessment initiation as direct choices over predefined alternatives rather than open-ended task generation. We instantiate this interface with Intern-Decision-4B~\citep{zhu2026interndecision,internlm2026decision}.

The selector receives the mission, available single, paired, or time-ordered observations, their temporal and spatial metadata, and all six assessment types (Figure~\ref{fig:mater}). Using its language-model head, the selector directly scores the Yes/No alternatives at designated output positions in a shared multimodal forward pass, without autoregressively generating a task list. The six decisions permit both multiple assessments and an empty selection. 

For scene $i$ and assessment $k$, let $\ell^+_{ik}$ and $\ell^-_{ik}$ denote the Yes and No option logits. The activation probability and binary decision are
\begin{equation}
 p_{ik}=\frac{e^{\ell^+_{ik}}}{e^{\ell^+_{ik}}+e^{\ell^-_{ik}}},\qquad
 \widehat y_{ik}=\mathbf{1}[p_{ik}>0.5].
 \label{eq:selector_scores}
\end{equation}
The predicted assessment set $\widehat{\mathcal K}_i=\{k:\widehat y_{ik}=1\}$, denoted by $S$ in Figure~\ref{fig:mater}, is passed to the executor. If $S=\emptyset$, the episode terminates; otherwise, the selected assessments are investigated.

\Needspace{12\baselineskip}
\paragraph{Learning task-initiation decisions.}
We adapt the selector using expert-verified scene-derived labels. For each assessment, supervision combines vocabulary-level cross-entropy for the target Yes/No option with cross-entropy over the two candidate options:
\begin{equation}
 \mathcal L_{\mathrm{sel}}
 =\frac{1}{B}\sum_{i=1}^{B}\sum_{k\in\mathcal K}
 w_{k,y_{ik}}\big(\ell_{\mathrm{vocab},ik}
 +\ell_{\mathrm{binary},ik}\big),
 \label{eq:trigger_loss}
\end{equation}
where $\ell_{\mathrm{vocab},ik}$ is the full-vocabulary loss, $\ell_{\mathrm{binary},ik}$ is the loss normalized over the Yes/No alternatives, and $w_{k,y_{ik}}$ balances task and class frequencies. We use low-rank adaptation (LoRA)~\citep{hu2021lora} in the language branch while keeping the pretrained base and visual parameters frozen. Further training details and the structured prompt are provided in Suppl.~Secs.~\ref{app:training}--\ref{app:mission}.

\subsection{Evidence-Grounded Assessment Executor}
\label{sec:executor}
For a nonempty assessment set, a Qwen3.5-4B tool-use policy~\citep{qwen2026qwen35} investigates the selected assessments. Conditioned on the mission, observations, selected set, tool catalog, and evidence history $H_i^t$, it chooses a typed tool call or a final response at each step:
\begin{equation}
 a_i^t\in\{\mathrm{ToolCall}(u,\theta):u\in\mathcal U\}\cup\{\mathrm{Final}\},
 \label{eq:executor_action}
\end{equation}
where $u$ identifies a tool and $\theta$ its arguments. The environment validates and executes each tool call, and the returned evidence and status update $H_i^{t+1}$. The policy can reuse retrieved evidence across assessments. Choosing \textsc{Final} produces task-scoped findings, unresolved items, and response suggestions where supported by the evidence.

\paragraph{Learning to execute selected tasks.}
We apply supervised fine-tuning (SFT) to the executor on 1,099 replayable demonstrations using assistant-token supervision. Each demonstration interleaves assistant tool calls and report text with environment responses; the training loss applies only to assistant-generated tokens. During training, the executor is conditioned on the assessments addressed by each demonstration. At inference, these are replaced by the selector's predicted assessment set. The selector and executor are trained separately.

\section{Experiments}
\label{sec:experiments}
We evaluate whether agents can identify warranted assessments under a standing mission and complete them with geospatial evidence. Beyond comparing complete systems, we examine how assessment multiplicity, selector--executor components, decision interfaces, and query information affect mission completion.

\paragraph{Evaluation metrics.}
\label{sec:metrics}
Following prior work on evaluating agent processes and
final outcomes~\citep{wang2026dora,
shabbir2025thinkgeo,
wang2024gta,ma2024mnms},
we extend this evaluation to the upstream decision of
whether and what to assess. We assess three aspects of mission-driven assessment:
\textit{assessment triggering} with Micro-F1, Macro-F1,
recall, and false-positive rate (FPR);
\textit{evidence acquisition} with knowledge sufficiency (KS);
and \textit{assessment completion} with Final,
evidence-limited handling (ELH), and strict supported
completion (SC). Micro- and macro-averaged scores use the
 suffixes $\mu$ and M, respectively; SC alone denotes SC-$\mu$.
Report judgments are AI-assisted and checked against recorded tool evidence, with 96\% agreement in an independent human review of 100 scene--task reports.
 Final, ELH, and SC are then aggregated deterministically
from stored judgments and execution traces (Suppl.~Sec.~\ref{app:scoring}).

\begin{table}[!htbp]
\centering
\caption{\textbf{Main results on \bench{}.} Assessment triggering evaluates when and what to assess; assessment execution covers evidence acquisition, reporting, and supported completion. Best and second-best results are marked in \textbf{bold} and \underline{underlined}, respectively.}
\label{tab:model_comparison}
\MiDATableFont
\setlength{\tabcolsep}{2pt}
\setlength{\arrayrulewidth}{0.3pt}
\renewcommand{\arraystretch}{1.08}
\newlength{\MiDAModelWidth}
\newlength{\MiDAMetricWidth}
\setlength{\MiDAModelWidth}{155pt}

\setlength{\MiDAMetricWidth}{\dimexpr(\textwidth-\MiDAModelWidth-18\tabcolsep-2\arrayrulewidth)/9\relax}
\begin{tabular}{@{}>{\raggedright\arraybackslash}p{\MiDAModelWidth}|*{4}{>{\centering\arraybackslash}p{\MiDAMetricWidth}}|*{5}{>{\centering\arraybackslash}p{\MiDAMetricWidth}}@{}}
\toprule
 & \multicolumn{4}{c|}{\textbf{Assessment Triggering}} & \multicolumn{5}{c}{\textbf{Assessment Execution}} \\
\cmidrule(lr){2-5}\cmidrule(l){6-10}
\textbf{Model} & \mbox{F1-$\mu$ $\uparrow$} & \mbox{F1-M $\uparrow$} & \mbox{Recall\,$\uparrow$} & \mbox{FPR $\downarrow$} & \mbox{KS $\uparrow$} & \mbox{Final $\uparrow$} & \mbox{ELH $\uparrow$} & \mbox{SC-$\mu$ $\uparrow$} & \mbox{SC-M $\uparrow$} \\
\midrule
\textcolor[rgb]{1.0,0.52,0.33}{\scriptsize$\bullet$}\, Baselines &  &  &  &  &  &  &  &  & \\
Qwen3-VL-235B~{\fontsize{7}{8}\selectfont\citep{qwen2025qwen3vl}} & \multicolumn{4}{c|}{\textit{Without triggering}} & \makebox[2.8em][r]{24.01} & \makebox[2.8em][r]{17.90} & \makebox[2.8em][r]{19.03} & \makebox[2.8em][r]{7.31} & \makebox[2.8em][r]{6.65}\\
GPT-5.4~{\fontsize{7}{8}\selectfont\citep{openai2026gpt54}} & \multicolumn{4}{c|}{\textit{Without triggering}} & \makebox[2.8em][r]{16.49} & \makebox[2.8em][r]{18.30} & \makebox[2.8em][r]{23.60} & \makebox[2.8em][r]{10.65} & \makebox[2.8em][r]{12.86}\\
\midrule
\textcolor[rgb]{0.0,0.48,0.90}{\scriptsize$\bullet$}\, Commercial Models &  &  &  &  &  &  &  &  & \\
Claude Sonnet 5.5~{\fontsize{7}{8}\selectfont\citep{anthropic2026sonnet55}} & \makebox[2.8em][r]{\underline{68.66}} & \makebox[2.8em][r]{64.67} & \makebox[2.8em][r]{62.42} & \makebox[2.8em][r]{3.69} & \makebox[2.8em][r]{\underline{45.93}} & \makebox[2.8em][r]{\underline{60.33}} & \makebox[2.8em][r]{\underline{66.53}} & \makebox[2.8em][r]{\underline{45.51}} & \makebox[2.8em][r]{\underline{39.81}}\\
GPT-5.4~{\fontsize{7}{8}\selectfont\citep{openai2026gpt54}} & \makebox[2.8em][r]{37.07} & \makebox[2.8em][r]{37.05} & \makebox[2.8em][r]{29.02} & \makebox[2.8em][r]{5.24} & \makebox[2.8em][r]{11.06} & \makebox[2.8em][r]{35.10} & \makebox[2.8em][r]{40.80} & \makebox[2.8em][r]{7.93} & \makebox[2.8em][r]{8.04}\\
GPT-5.6-Sol~{\fontsize{7}{8}\selectfont\citep{openai2026gpt56sol}} & \makebox[2.8em][r]{59.07} & \makebox[2.8em][r]{57.11} & \makebox[2.8em][r]{\underline{66.60}} & \makebox[2.8em][r]{11.19} & \makebox[2.8em][r]{25.47} & \makebox[2.8em][r]{42.40} & \makebox[2.8em][r]{49.43} & \makebox[2.8em][r]{24.22} & \makebox[2.8em][r]{22.78}\\
Gemini 3 Flash~{\fontsize{7}{8}\selectfont\citep{google2025gemini3flash}} & \makebox[2.8em][r]{66.02} & \makebox[2.8em][r]{\underline{65.01}} & \makebox[2.8em][r]{56.99} & \makebox[2.8em][r]{2.98} & \makebox[2.8em][r]{33.19} & \makebox[2.8em][r]{44.57} & \makebox[2.8em][r]{48.90} & \makebox[2.8em][r]{15.87} & \makebox[2.8em][r]{15.18}\\
Grok 4.3~{\fontsize{7}{8}\selectfont\citep{xai2026grok43}} & \makebox[2.8em][r]{34.69} & \makebox[2.8em][r]{30.55} & \makebox[2.8em][r]{28.39} & \makebox[2.8em][r]{6.70} & \makebox[2.8em][r]{5.43} & \makebox[2.8em][r]{34.83} & \makebox[2.8em][r]{35.43} & \makebox[2.8em][r]{4.59} & \makebox[2.8em][r]{3.25}\\
\midrule
\textcolor[rgb]{0.35,0.68,0.24}{\scriptsize$\bullet$}\, Open-Source Models &  &  &  &  &  &  &  &  & \\
Qwen3.5-4B~{\fontsize{7}{8}\selectfont\citep{qwen2026qwen35}} & \makebox[2.8em][r]{39.34} & \makebox[2.8em][r]{39.47} & \makebox[2.8em][r]{37.58} & \makebox[2.8em][r]{10.15} & \makebox[2.8em][r]{25.47} & \makebox[2.8em][r]{34.70} & \makebox[2.8em][r]{36.07} & \makebox[2.8em][r]{4.18} & \makebox[2.8em][r]{4.87}\\
Qwen3-VL-235B~{\fontsize{7}{8}\selectfont\citep{qwen2025qwen3vl}} & \makebox[2.8em][r]{43.07} & \makebox[2.8em][r]{44.70} & \makebox[2.8em][r]{51.57} & \makebox[2.8em][r]{16.70} & \makebox[2.8em][r]{33.82} & \makebox[2.8em][r]{36.03} & \makebox[2.8em][r]{36.93} & \makebox[2.8em][r]{6.89} & \makebox[2.8em][r]{8.99}\\
Gemma 4 26B A4B~{\fontsize{7}{8}\selectfont\citep{google2026gemma4}} & \makebox[2.8em][r]{24.83} & \makebox[2.8em][r]{24.60} & \makebox[2.8em][r]{14.82} & \makebox[2.8em][r]{\textbf{0.87}} & \makebox[2.8em][r]{6.26} & \makebox[2.8em][r]{39.10} & \makebox[2.8em][r]{40.97} & \makebox[2.8em][r]{3.34} & \makebox[2.8em][r]{3.41}\\
MiMo-V2.5~{\fontsize{7}{8}\selectfont\citep{xiaomi2026mimo25}} & \makebox[2.8em][r]{38.30} & \makebox[2.8em][r]{38.09} & \makebox[2.8em][r]{34.86} & \makebox[2.8em][r]{8.96} & \makebox[2.8em][r]{22.34} & \makebox[2.8em][r]{44.23} & \makebox[2.8em][r]{47.63} & \makebox[2.8em][r]{16.49} & \makebox[2.8em][r]{14.92}\\
MiniMax M3.1 Flash~{\fontsize{7}{8}\selectfont\citep{minimax2026m31flash}} & \makebox[2.8em][r]{42.03} & \makebox[2.8em][r]{44.15} & \makebox[2.8em][r]{52.82} & \makebox[2.8em][r]{18.72} & \makebox[2.8em][r]{38.00} & \makebox[2.8em][r]{35.30} & \makebox[2.8em][r]{37.43} & \makebox[2.8em][r]{17.95} & \makebox[2.8em][r]{20.21}\\
DeepSeek-V4.1-Flash~{\fontsize{7}{8}\selectfont\citep{deepseek2026v41flash}} & \makebox[2.8em][r]{50.87} & \makebox[2.8em][r]{51.05} & \makebox[2.8em][r]{57.83} & \makebox[2.8em][r]{13.21} & \makebox[2.8em][r]{35.07} & \makebox[2.8em][r]{51.47} & \makebox[2.8em][r]{56.77} & \makebox[2.8em][r]{33.40} & \makebox[2.8em][r]{34.96}\\
Step 3.7 Flash~{\fontsize{7}{8}\selectfont\citep{stepfun2026step37}} & \makebox[2.8em][r]{49.31} & \makebox[2.8em][r]{46.35} & \makebox[2.8em][r]{41.13} & \makebox[2.8em][r]{4.88} & \makebox[2.8em][r]{30.27} & \makebox[2.8em][r]{45.77} & \makebox[2.8em][r]{49.33} & \makebox[2.8em][r]{27.56} & \makebox[2.8em][r]{24.44}\\
GLM-4.6V~{\fontsize{7}{8}\selectfont\citep{zai2025glm46v}} & \makebox[2.8em][r]{47.00} & \makebox[2.8em][r]{45.03} & \makebox[2.8em][r]{52.40} & \makebox[2.8em][r]{13.41} & \makebox[2.8em][r]{36.95} & \makebox[2.8em][r]{38.63} & \makebox[2.8em][r]{39.53} & \makebox[2.8em][r]{15.66} & \makebox[2.8em][r]{15.37}\\
\midrule
\textbf{MATER} & \makebox[2.8em][r]{\textbf{88.09}} & \makebox[2.8em][r]{\textbf{85.22}} & \makebox[2.8em][r]{\textbf{89.56}} & \makebox[2.8em][r]{\underline{2.62}} & \makebox[2.8em][r]{\textbf{71.82}} & \makebox[2.8em][r]{\textbf{82.70}} & \makebox[2.8em][r]{\textbf{86.47}} & \makebox[2.8em][r]{\textbf{65.97}} & \makebox[2.8em][r]{\textbf{57.87}}\\
\bottomrule
\end{tabular}
\end{table}

\paragraph{Evaluation methods.}
\label{sec:model_comparison}
We compare \mater{} with eight open-source and five commercial
models (Table~\ref{tab:model_comparison}).
Each comparator generatively selects a possibly empty subset
of six assessments from the standing mission and observations,
then executes the selected tasks using the same model and tools.
We also evaluate Qwen3-VL-235B and GPT-5.4 without selection,
sending every scene directly to execution.
These executor-only baselines have no triggering scores.
Model configurations appear in Suppl.~Sec.~\ref{app:compared_models}.

\paragraph{Implementation details.}
\label{sec:setup}
The \mater{} selector and executor are trained separately on
1,359 scenes and 1,099 linked demonstrations, respectively.
Both use language-branch LoRA with frozen pretrained and
visual parameters.
All methods share the standing mission and tool environment.
Each episode allows up to eight tool attempts and nine executor
generations, each capped at 2,048 new tokens within a
16,384-token context.
Training schedules, checkpoints, decoding settings, and API
configurations appear in Suppl.~Sec.~\ref{app:training}.

\subsection{Benchmark Results}

\noindent\textbf{Mission-driven assessment remains challenging for general-purpose agents.}
Table~\ref{tab:model_comparison} shows that the strongest commercial and open-source models, Claude Sonnet 5.5 and DeepSeek-V4.1-Flash, achieve 45.51\% and 33.40\% SC, respectively. In contrast, \mater{} achieves 82.70\% Final and 65.97\% SC, exceeding the strongest comparator by 20.46 percentage points in SC. Of the 479 warranted assessments, \mater{} correctly selects 429 but completes only 316 with supported findings, highlighting the gap between assessment initiation and completion.

\smallskip
\noindent\textbf{Correct stopping alone is not enough.}
\mater{} correctly stops on 179 of 188 no-assessment scenes while achieving 75.16\% Final on positive scenes. In contrast, Gemma 4 26B A4B correctly stops on 187 no-assessment scenes but achieves only 2.72\% positive-scene Final. This contrast shows that correct stopping alone does not ensure successful assessment completion. Allowing supported partial findings and justified uncertainty increases \mater{}'s score to 86.47\% ELH (Suppl.~Table~\ref{tab:final500_breakdown}).

\begin{figure}[!htbp]
\centering
\includegraphics[width=.63\linewidth]{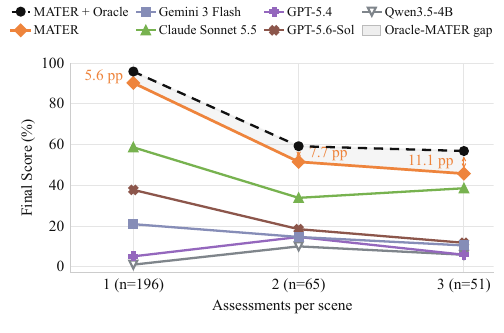}
\caption{\textbf{Final scores by assessment multiplicity.} Oracle uses reference task sets with the same \mater{} executor. Annotations show Oracle--\mater{} gaps in percentage points (pp).}
\label{fig:multiplicity}
\end{figure}

\subsection{Assessment Multiplicity and Oracle Selection}
\label{sec:multiplicity}

\noindent\textbf{Multiple warranted assessments increase the completion burden.}
Figure~\ref{fig:multiplicity} groups the 312 positive evaluation scenes by the number of warranted assessments. \mater{} achieves the highest Final score among non-oracle systems in each group, but its score declines from approximately 90\% with one assessment to 52\% with two and 46\% with three. Meanwhile, the Oracle--MATER gap increases from 5.6 to 7.7 and 11.1 percentage points, respectively. The declining performance even under oracle selection indicates that multi-assessment execution remains challenging, while the growing gap highlights the increasing impact of selection errors.

\subsection{Selection and Query-Information Analysis}
\label{sec:protocol}

\noindent\textbf{Explicit selection improves stopping but can miss warranted tasks.}
Without selection, Qwen3-VL-235B and GPT-5.4 achieve
17.90\% and 18.30\% Final, versus 36.03\% and 35.10\%
in their full-system runs. Their positive-task SC,
however, increases slightly from 6.89\% to 7.31\% and
from 7.93\% to 10.65\%, respectively. Bypassing
selection avoids some missed initiations but also
sends no-assessment scenes to execution, highlighting
the trade-off between correct stopping and task coverage.

\begin{figure}[!htbp]
\centering
\includegraphics[width=.60\linewidth]{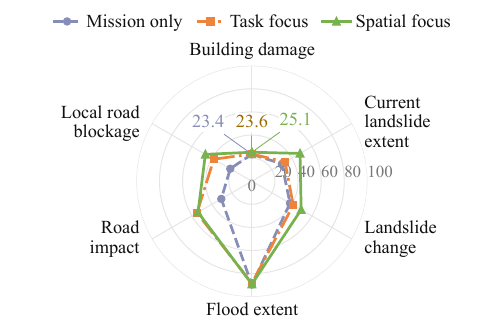}
\caption{\textbf{Query information and assessment initiation.} Per-task Trigger F1 for GPT-5.4 in separate selection-only (A-only) runs on the 500 evaluation scenes under Q1 (mission only), Q2 (+ task focus), and Q3 (+ spatial focus). No tool execution is involved.}
\label{fig:query_radar}
\end{figure}

\Needspace{12\baselineskip}
\noindent\textbf{Query guidance improves assessment selection across tasks.}
In separate GPT-5.4 selection-only runs under Q1--Q3,
Figure~\ref{fig:query_radar} shows uneven per-task
Trigger F1 gains: spatial focus particularly benefits
landslide-related assessments, while flood extent
remains relatively strong and building-damage triggering
changes little. These results demonstrate that query
guidance can improve assessment selection across
diverse disaster tasks, with task-dependent gains.

\subsection{Selector--Executor Component Analysis}
\label{sec:component_analysis}

\begin{table}[!htbp]
\centering
\caption{\textbf{Selector--executor components.} Scores are reported in \%. Detailed results appear in Suppl.~Sec.~\ref{app:ablation}.}
\label{tab:component_ablation}
\MiDATableFont
\setlength{\tabcolsep}{2pt}
\renewcommand{\arraystretch}{1.05}
\begin{tabular*}{\linewidth}{@{\extracolsep{\fill}}llccc@{}}
\toprule
\textbf{Selector} & \textbf{Executor} & \textbf{F1-M} $\uparrow$ & \textbf{Final} $\uparrow$ & \textbf{SC} $\uparrow$ \\
\midrule
Generative & Base & 39.47 & 34.70 & 4.18 \\
Structured & Base & \textbf{85.22} & 47.83 & 18.16 \\
Generative & SFT & 39.47 & 42.50 & 17.33 \\
Structured & SFT & \textbf{85.22} & \textbf{82.70} & \textbf{65.97} \\
\bottomrule
\end{tabular*}

\end{table}

\noindent\textbf{Structured selection and executor adaptation
are complementary.}
Table~\ref{tab:component_ablation} compares an unadapted
generative Qwen3.5-4B selector with a trained structured
Intern-Decision-4B selector that directly scores six binary
decisions, each paired with base and SFT executors.
With the base executor fixed, the structured selector
raises Trigger Macro-F1 from 39.47\% to 85.22\%,
KS from 25.47\% to 74.74\%, and SC from 4.18\%
to 18.16\%. Executor SFT further raises SC to 65.97\%
with the structured selector, compared with 17.33\%
under the generative selector.

\subsection{Selection-Interface Ablation}
\label{sec:interface_ablation}

\begin{table}[!htbp]
\centering
\caption{\textbf{Selection-interface ablation.} Scores in \%; latency is the median in ms. Complete metrics appear in Suppl.~Table~\ref{tab:interface_ablation_full}.}
\label{tab:interface_ablation}
\MiDATableFont
\setlength{\tabcolsep}{0.8pt}
\renewcommand{\arraystretch}{1.05}
\begin{tabular*}{\linewidth}{@{\extracolsep{\fill}}llcccc@{}}
\toprule
\textbf{Init.} & \textbf{Interface} & \textbf{F1-M} $\uparrow$ & \textbf{FPR} $\downarrow$ & \textbf{SC} $\uparrow$ & \textbf{Latency} $\downarrow$ \\
\midrule
 & Task List & 76.31 & \textbf{2.74} & 43.84 & 950 \\
Qwen3.5 & Gen. JSON & 78.25 & 3.73 & 49.48 & 4,538 \\
 & Typed & \textbf{78.75} & 2.94 & \textbf{52.40} & \textbf{737} \\
\midrule
\multirow{2}{*}{Intern-Decision} & Gen. JSON & 82.91 & \textbf{1.63} & 62.42 & 4,614 \\
 & Typed & \textbf{85.22} & 2.62 & \textbf{65.97 } & \textbf{514} \\
\bottomrule
\end{tabular*}

\end{table}

We compare LoRA-trained selection interfaces across
Qwen3.5-4B and Intern-Decision-4B initializations, using
the same training scenes and a fixed executor
(Table~\ref{tab:interface_ablation}). Task List generates
selected task IDs (Qwen3.5-4B only), Generative JSON
produces six Yes/No fields, and Typed Decision scores
six binary choices in one pass. Compared with Generative
JSON, Typed Decision improves Trigger Macro-F1 and SC
under both initializations. On Qwen3.5-4B, SC increases
from 49.48\% to 52.40\%, with a 6.2$\times$ reduction
in median latency. On Intern-Decision-4B, SC rises from
62.42\% to 65.97\%, alongside a 9.0$\times$ latency
reduction. Overall, Typed Decision better aligns with the demands of
time-sensitive disaster assessment by enabling faster,
more accurate assessment selection and higher supported
completion.

\subsection{Generalization Analysis}
\label{sec:generalization}
\begin{table}[!htbp]
\centering
\caption{\textbf{Generalization results.}
Both stages are retrained without the held-out sources or events.
$N$ denotes evaluation scenes. }
\label{tab:generalization}
\MiDATableFont
\setlength{\tabcolsep}{2pt}
\renewcommand{\arraystretch}{1.05}
\begin{tabular*}{\linewidth}{@{\extracolsep{\fill}}lcccc@{}}
\toprule
\textbf{Held-out set} & $N$ & \textbf{F1-$\mu$} $\uparrow$ & \textbf{FPR} $\downarrow$ & \textbf{SC} $\uparrow$ \\
\midrule
xBD & 229 & 68.17 & 10.58 & 84.76 \\
DisasterM3 & 78 & 86.22 & 6.12 & 40.43 \\
RescueNet & 26 & 63.83 & 10.68 & 50.94 \\
\midrule
Six held-out events & 296 & 78.80 & 0.99 & 50.37 \\
\bottomrule
\end{tabular*}
\end{table}

For source-level generalization, we retrain both stages
after excluding each held-out dataset from selector
training scenes and linked executor demonstrations,
while keeping the tool environment and inference budgets fixed.
Table~\ref{tab:generalization} shows variation
across sources, with SC reaching 84.76\% on xBD, 40.43\%
on DisasterM3, and 50.94\% on RescueNet.
We evaluate event-level generalization by withholding
six event groups and excluding scenes with untraceable
event identities. On 296 held-out-event scenes, \mater{}
achieves 78.80\% Trigger Micro-F1 and 50.37\% SC.

\section{Related Work}
\label{sec:related}
\paragraph{Geospatial agents and disaster benchmarks.}
DORA~\citep{wang2026dora} evaluates expert-specified disaster tasks with replayable tools; Earth-Agent and Earth-Bench~\citep{feng2026earthagent} investigate tool-mediated Earth observation, while GeoMM~\citep{xiao2026geomm} targets multimodal geoscience reasoning. These systems evaluate execution after a task has been specified. We instead evaluate the upstream decision of which assessments warrant investigation under a standing mission.

\paragraph{Proactive agents and typed decisions.}
ProAct~\citep{zhu2026proact} and ProactiveMobile~\citep{kong2026proactivemobile} study proactive response to context or intent. We instead test multi-label initiation, including the option to initiate nothing. Jev~\citep{typesafe2026jev} and Intern-Decision~\citep{zhu2026interndecision} motivate \mater{}'s shared-pass structured task choices before generative tool use.

\paragraph{Evaluating evidence and agent processes.}
Factorized deep-search evaluation~\citep{song2025demystifying} separates evidence retrieval from faithful use; CodeV~\citep{hou2026codev} evaluates grounded visual tool use. \bench{} additionally distinguishes scene-derived assessment labels from claims supported by retrieved tool evidence. Geospatial dataset deduplication~\citep{adimoolam2026leakage} motivates careful train--evaluation partitioning.

\section{Conclusion}
\label{sec:conclusion}

In this work, we introduce \bench{}, a benchmark for evaluating mission-driven disaster assessment. By combining six assessment types, expert-verified initiation labels, and replayable geospatial tools, \bench{} evaluates assessment selection, evidence acquisition, and evidence-supported reporting. 
Experiments on 13 general-purpose models reveal substantial challenges, with the strongest achieving 45.51\% strict supported completion.
 We further present \mater{}, a decision-first reference agent that improves this score to 65.97\%. Additional analyses of query information, assessment multiplicity, and selector--executor components reveal persistent challenges in both assessment initiation and evidence-grounded execution. We envision \bench{} as a foundation for developing geospatial agents that autonomously identify and complete warranted assessments as new observations arrive.

\FloatBarrier
\section*{LLM Usage Statement}
Large language models (LLMs) were used to assist with manuscript drafting, language polishing, and evidence-based content review for the Final, ELH, and SC evaluations. The aggregate metrics are computed deterministically from stored review judgments and execution records. The authors take full responsibility for the manuscript's content and conclusions.
\begingroup
\hypersetup{hidelinks}
\Needspace{10\baselineskip}
\renewcommand{\bibfont}{\normalfont\fontsize{10pt}{11pt}\selectfont}
\setlength{\bibhang}{1em}
\setlength{\bibsep}{4pt plus 1pt minus 1pt}
\bibliographystyle{plainnat}
\bibliography{references}
\endgroup

\clearpage
\appendix
\raggedbottom
\setlength{\textfloatsep}{10pt plus 2pt minus 2pt}
\setlength{\intextsep}{8pt plus 2pt minus 2pt}
\clubpenalty=10000
\widowpenalty=10000
\displaywidowpenalty=10000
\makeatletter
\setlength{\@fptop}{0pt}
\setlength{\@fpsep}{14pt plus 2pt minus 2pt}
\makeatother

\setcounter{page}{1}
\renewcommand{\thepage}{S\arabic{page}}
\pdfbookmark[0]{Supplementary Material}{supplementary-material}
\begingroup
\centering
{\large\bfseries From Queries to Missions: Learning When and What to Assess in Disaster Agents\par}
\vspace{1pt}
{\normalsize Supplementary Material\par}
\endgroup

\section{Task and Source Accounting}
\label{app:accounting}

\begin{table}[H]
\centering
\caption{\textbf{Task specification and evaluation in geospatial-agent benchmarks.}
The last two columns indicate whether each decision is scored (\ding{51} yes, \ding{55} no).
Correct stopping means selecting no assessment when none is warranted.}
\label{tab:benchmark_comparison}
\MiDATableFont
\setlength{\tabcolsep}{2pt}
\renewcommand{\arraystretch}{0.9}
\begin{tabular*}{\textwidth}{@{\extracolsep{\fill}}llllcc@{}}
\toprule
Benchmark & Evaluation set & Task input & Evaluation scope & Initiation & Correct stop \\
\midrule
ThinkGeo~{\scriptsize\citep{shabbir2025thinkgeo}} & 486 tasks & Task-specific query & Steps and answer & \ding{55} & \ding{55} \\
Earth-Bench~{\scriptsize\citep{feng2026earthagent}} & 248 tasks & Task-specific query & Steps and answer & \ding{55} & \ding{55} \\
OpenEarthAgent~{\scriptsize\citep{shabbir2026openearthagent}} & 1,169 instances & Task-specific query & Steps and answer & \ding{55} & \ding{55} \\
DORA~{\scriptsize\citep{wang2026dora}} & 515 tasks & Task-specific query & Steps and answer & \ding{55} & \ding{55} \\
\midrule
\textbf{\bench{} (ours)} & 500 scenes & Standing mission &
Selection, evidence, report & \ding{51} & \ding{51} \\
\bottomrule
\end{tabular*}
\end{table}

In the four prior benchmarks in Table~\ref{tab:benchmark_comparison}, the
query specifies the task. In \bench{}, the agent receives the same standing
mission for every scene and selects any warranted assessments from six types.
Of the 500 evaluation scenes, 188 warrant none and reward a correct stop.
The selector receives optical red--green--blue (RGB) imagery and synthetic aperture radar (SAR) imagery rendered for display.
Depending on the scene, the executor can use tools to retrieve evidence from
elevation and slope rasters, population grids, road networks, mapped facilities
and building footprints, and satellite-derived surface-water maps.

\begin{table}[H]
\centering
\caption{\textbf{MiDA-Bench dataset statistics.}
Positive scenes contain at least one warranted assessment; demonstrations are associated with training scenes.}
\label{tab:inventory}
\MiDATableFont
\setlength{\tabcolsep}{4pt}
\renewcommand{\arraystretch}{0.9}
\begin{tabular*}{\textwidth}{@{\extracolsep{\fill}}lccccccc@{}}
\toprule
Split & Scenes & \shortstack{Positive\\scenes} & \shortstack{No-assessment\\scenes} & \shortstack{Image\\instances} & \shortstack{Positive\\scene--task labels} & \shortstack{Negative\\scene--task labels} & \shortstack{Executor\\demos}\\
\midrule
Training & 1,359 & 889 & 470 & 2,180 & 1,481 & 6,673 & 1,099\\
Evaluation & 500 & 312 & 188 & 880 & 479 & 2,521 & --\\
\bottomrule
\end{tabular*}
\end{table}

\bench{} contains 1,359 training scenes and 500 evaluation scenes,
with six assessment-initiation labels per scene. The training set
includes 889 scenes with at least one warranted assessment and
470 no-assessment scenes; the corresponding counts in evaluation
are 312 and 188. Each scene has six binary assessment-initiation labels
derived from the observations and predefined assessment criteria.

Table~\ref{tab:inventory} summarizes the scene, image, and
scene--task label counts in both splits. Positive scene--task
labels outnumber positive scenes because a scene can warrant
multiple assessments; executor demonstrations are counted
separately from training scenes.

\begin{table}[H]
\centering
\caption{\textbf{Assessment-label counts and executor demonstrations.} Scene--task labels for 1,359 training and 500 evaluation scenes; task occurrences across 1,099 executor trajectories. Multi-assessment trajectories contribute to multiple rows.}
\label{tab:labels}
\MiDATableFont
\setlength{\tabcolsep}{5pt}
\renewcommand{\arraystretch}{0.9}
\begin{tabular*}{\textwidth}{@{\extracolsep{\fill}}lccccc@{}}
\toprule
& \multicolumn{2}{c}{\textbf{Selector training}} & \multicolumn{1}{c}{\textbf{Executor training}} & \multicolumn{2}{c}{\textbf{Evaluation}}\\
\cmidrule(lr){2-3}\cmidrule(lr){4-4}\cmidrule(l){5-6}
Assessment type & Positive & Negative & Task occurrences & Positive & Negative\\
\midrule
Building damage & 442 & 917 & 521 & 201 & 299\\
Current landslide extent & 313 & 1,046 & 278 & 74 & 426\\
Landslide-related change & 83 & 1,276 & 83 & 45 & 455\\
Flood extent & 282 & 1,077 & 171 & 56 & 444\\
Road impact & 285 & 1,074 & 161 & 71 & 429\\
Local road blockage & 76 & 1,283 & 101 & 32 & 468\\
\midrule
\textbf{Total} & \textbf{1,481} & \textbf{6,673} & \textbf{1,315} & \textbf{479} & \textbf{2,521}\\
\bottomrule
\end{tabular*}
\end{table}

Table~\ref{tab:labels} breaks down positive and negative
initiation labels by assessment type and reports the corresponding
occurrences in executor demonstrations. Building damage is the
most frequent positive assessment in both splits. The 1,315
demonstrated task occurrences exceed the 1,099 episodes because
multi-assessment trajectories contribute to more than one type.

\paragraph{Data partitioning and leakage control.} 
The training and evaluation sets include single-image observations, pre/post image pairs, and multi-temporal image sequences. Native annotations, derived reference geometry, and recorded specialist predictions retain separate provenance.
\bench{} adopts a source-specific hybrid splitting strategy. For
datasets with identifiable disaster events, scenes are partitioned
at the event level; for other sources, we follow the original
dataset training and validation partitions. Training demonstrations
are constructed exclusively from training scenes, while evaluation
reference labels, masks, and teacher trajectories are not provided
as model inputs.

\begin{figure}[p]
\begin{minipage}[c][.995\textheight][c]{\linewidth}
\centering
\includegraphics[width=\linewidth,height=.90\textheight,keepaspectratio]{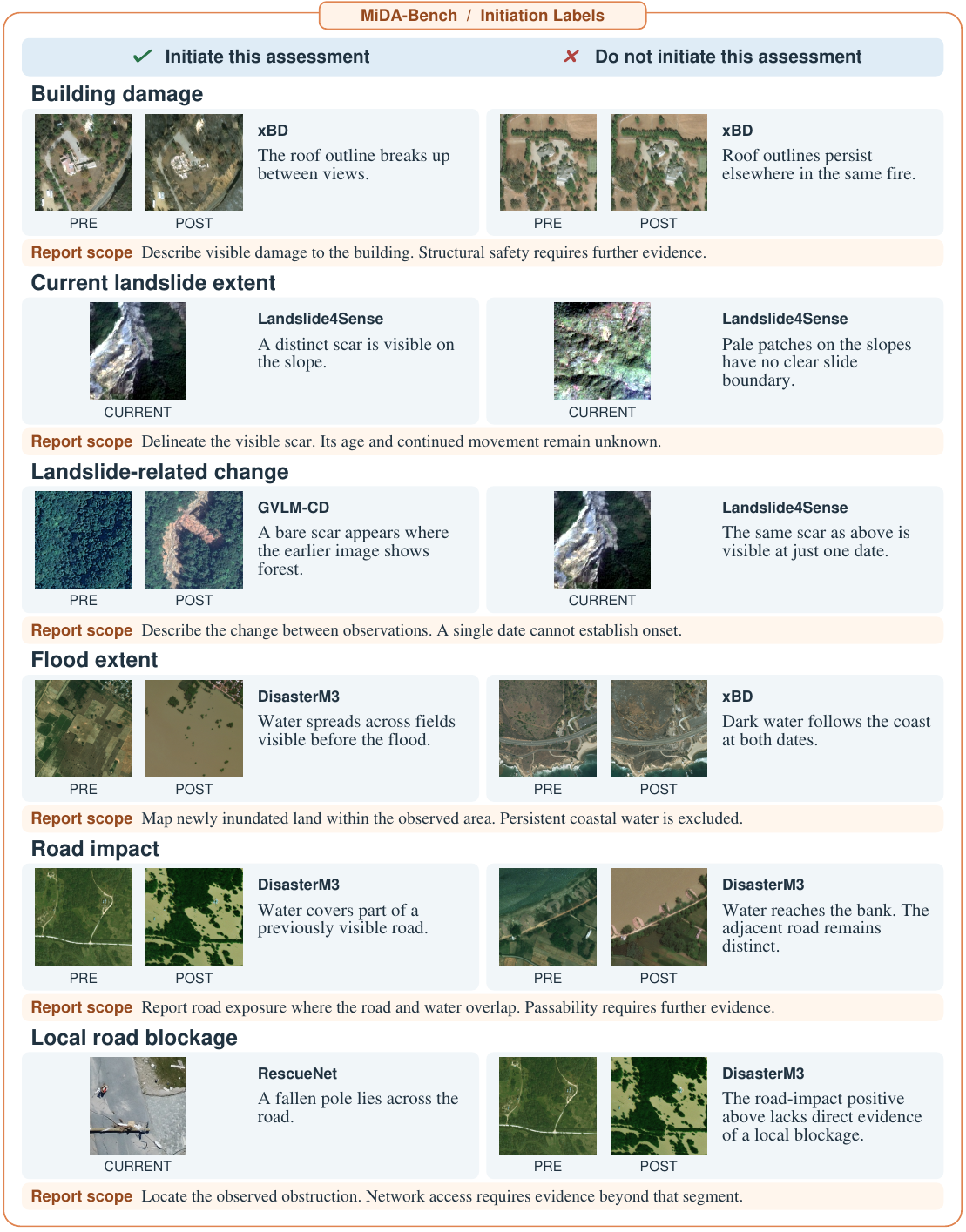}
\caption{\textbf{Evidence boundaries for assessment initiation.}
Each row contrasts observations that warrant initiating
an assessment with those that do not.
Negative decisions are assessment-specific: a scene may
still contain disaster impacts or warrant other assessments.
The report-scope notes distinguish observable evidence
from conclusions requiring additional information.}
\label{fig:initiation_boundary}
\end{minipage}
\end{figure}

\paragraph{Assessment label construction and verification.}
We construct assessment-initiation reference labels through
native annotation mapping, independent expert assessment,
VLM-assisted review, and final expert verification.
Native annotations provide initial labels only for the
assessment types and observation footprints they directly
support; unsupported scene--task pairs remain \emph{unknown}
rather than being treated as negative.
Remote-sensing experts independently assess all six
assessment types, with VLM judgments serving only as
auxiliary references during subsequent review.
Experts then verify all 1,859 scenes, resolve discrepancies,
and assign the final labels.
A positive label indicates that the observed evidence
warrants initiating an assessment, even when the corresponding
disaster impact cannot be confirmed.
Conversely, a negative label indicates insufficient grounds
for initiating that assessment, not the absence of the impact.
All labels are binary after expert verification and undergo
systematic consistency and numerical sanity checks.
Figure~\ref{fig:initiation_boundary} illustrates
these assessment-specific boundaries through paired examples,
highlighting the roles of observation timing, affected features,
and their spatial relationships to hazards.

\paragraph{Assessment-conditioned execution trajectories.}
We collect 1,099 replayable execution trajectories linked
to the 889 positive training scenes, comprising 894 distinct
episode case IDs and 1,816 image references.
Each trajectory is conditioned on one or more warranted
assessments and records tool interactions, retrieved
evidence, and the final response.
The collection includes 932 single-assessment and 167
multi-assessment trajectories, with 118 involving two
assessments and 49 involving three.
The trajectories cover all reference-positive assessments
in 633 training scenes and partially cover the remaining
256 scenes. The 381 uncovered positive scene--task pairs
comprise 178 road-impact, 153 flood-extent, 35 current-landslide,
eight road-blockage, and seven building-damage assessments.

\section{Training and Inference Details}
\label{app:training}

\begin{table}[H]
\centering
\caption{\textbf{Training configurations.} LoRA: low-rank adaptation; GPU: graphics processing unit. Selector loss is averaged over scenes; executor loss is normalized by supervised assistant tokens.}
\label{tab:training}
\MiDATableFont
\setlength{\tabcolsep}{3pt}
\renewcommand{\arraystretch}{0.9}
\begin{tabular*}{\textwidth}{@{\extracolsep{\fill}}lcccccccc@{}}
\toprule
Module & \shortstack{Scenes /\\episodes} & \shortstack{Epochs /\\updates} & \shortstack{Batch\\per GPU / total} & \shortstack{Learning\\rate} & \shortstack{Weight\\decay} & \shortstack{LoRA\\rank / scale} & \shortstack{Context\\limit} & \shortstack{Image-pixel\\range}\\
\midrule
Selector & 1,359 & 4 / 228 & 8 / 24 & $5\times10^{-5}$ & 0.01 & 8 / 16 & 8,192 & $2^{16}$--$2^{20}$\\
Executor & 1,099 & 2 / 246 & 3 / 9 & $10^{-4}$ & 0 & 16 / 32 & 16,384 & $2^{14}$--$2^{18}$\\
\bottomrule
\end{tabular*}
\par\vspace{4pt}
\begin{minipage}{\textwidth}
\MiDATableFont
Both modules use 3 GPUs, gradient accumulation of 1, gradient clipping at 1, and LoRA dropout of 0.
Checkpoints are taken at the final epoch (selector: 4; executor: 2).
\end{minipage}
\end{table}

The selector uses Intern-Decision-4B, and the executor uses
Qwen3.5-4B with separately initialized language LoRA adapters.
Both retain frozen pretrained base and visual parameters and
use bfloat16 base weights, float32 adapters, and scaled dot-product attention (SDPA).
The reported checkpoints are from the final training epochs.

Table~\ref{tab:training} summarizes the optimization and input
settings of the separately trained modules. The executor uses
a longer context window and higher LoRA rank for tool-use
trajectories. The selector adapts language-attention and hybrid-attention
projections with class-balanced vocabulary and binary-option
cross-entropy. Its initiation threshold is 0.5.
The executor uses assistant-token supervised fine-tuning (SFT) with a constant learning
rate.

Inference allows at most eight attempted tool calls (including
invalid calls) and nine executor generations, each capped at
2,048 new tokens within a 16,384-token context.
Local Qwen uses greedy decoding with thinking disabled.
Application programming interface (API) adapters normalize transport formats while preserving tool
arguments and content. Network retries are recorded separately
from agent actions. An empty selector decision ends the episode;
executor-only controls start execution for every scene.

\subsection{Compared Models and Baselines}
\label{app:compared_models}
Table~\ref{tab:model_comparison} reports eight open-source
and five commercial comparators. In full-system evaluation,
each comparator uses its own model for generative assessment
selection and tool-based execution under the shared mission,
observation inputs, tool catalog, and interaction budget,
without benchmark-specific training.

\paragraph{Open-source models.}
The comparison includes Qwen3.5-4B~\citep{qwen2026qwen35},
Qwen3-VL-235B-A22B-Instruct~\citep{qwen2025qwen3vl},
Gemma 4 26B A4B~\citep{google2026gemma4},
MiMo-V2.5~\citep{xiaomi2026mimo25},
MiniMax M3.1 Flash~\citep{minimax2026m31flash},
DeepSeek-V4.1-Flash~\citep{deepseek2026v41flash},
Step 3.7 Flash~\citep{stepfun2026step37}, and
GLM-4.6V~\citep{zai2025glm46v}.
Untrained Qwen3.5-4B also serves as the local executor reference.

\paragraph{Commercial models.}
We evaluate Claude Sonnet 5.5~\citep{anthropic2026sonnet55},
GPT-5.4~\citep{openai2026gpt54},
GPT-5.6-Sol~\citep{openai2026gpt56sol},
Gemini 3 Flash Preview~\citep{google2025gemini3flash},
and Grok 4.3~\citep{xai2026grok43} under the recorded API
configurations.

\paragraph{Executor-only controls.}
Qwen3-VL-235B and GPT-5.4 are also evaluated without an
explicit selection stage. Every scene proceeds to tool-based
execution with the same mission and evidence environment.
Trigger scores do not apply to these runs. The reported
Final and evidence-limited handling (ELH) metrics average across all scenes, whereas
Macro-F1 and macro-averaged strict supported completion (SC) average across assessment types.

\Needspace{6\baselineskip}
\section{One Shared Standing Mission and Information Access}
\label{app:mission}
Both modules use the following standing mission during
training and evaluation:
\begin{quote}
\small\sffamily\interlinepenalty=10000
\standingmission
\end{quote}

The same mission text appears in all 1,859 selector records
(training and evaluation) and 1,599 executor records
(demonstrations and evaluation inputs). The selector instructions specify the
six binary decisions and initiation criteria; the executor
instructions specify tool use and reporting formats.
The six assessment types and the 14 tool interfaces are
shared catalogs across scenes.

During training, the executor is conditioned on the positive
assessment subset addressed by each demonstration. At
inference, the executor instead receives the selector's
predicted task set. Native reference masks, reference-positive
task labels, teacher tool paths, and reference Finals are not
policy inputs. Tool documentation describes available
operations, their arguments, and response formats.
Final reports are assessed against returned evidence.

\section{Tool Families and Execution Semantics}
\label{app:tools}
The environment provides 14 typed tool interfaces in three
families:
\begin{enumerate}\setlength\itemsep{2pt}
\item Five cached assessment/context readers: task assessment,
 candidate intersection, prediction--population overlap,
 candidate--terrain relation, and predicted-region historical context.
\item Four evidence/context readers: mission evidence,
 road-service context, delivered reports, and same-session evidence detail.
\item Five geospatial operations: inspection capacity,
 medical-access candidates, impact evolution,
 impact timeline rendering, and surface-water evolution.
\end{enumerate}
These interfaces span the registered \texttt{measure}/\allowbreak\texttt{gis},
\texttt{mission}/\allowbreak\texttt{evidence}/\allowbreak\texttt{planning}, and
\texttt{planning}/\allowbreak\texttt{analysis}/\allowbreak\texttt{vis} namespaces.
The catalog is shared across scenes; available assets and
supported operations are determined by scene evidence.

The runtime checks typed arguments, scene bindings, units,
and evidence references. Invalid and repeated attempts consume
the interaction budget. Cached specialist predictions provide
fixed outputs, while geographic information system (GIS) operations compute over scene evidence.
Each result is interpreted at its supported scope: a
road--water intersection indicates exposure, while current
vehicle accessibility requires additional road-condition evidence.
Temporal operations use the delivered observations and their
evidence cutoffs.

The 1,099 demonstrations contain 2,017 tool calls.
Replay compatibility was checked against recorded execution
logs; the evaluation environment uses the recorded specialist
outputs and scene-bound geospatial inputs. Section~\ref{app:worked_examples} illustrates how these tools support individual reports.

\section{Evaluation Metrics and Scoring Details}
\label{app:scoring}
The 500-scene evaluation set comprises 312 scenes requiring
at least one assessment and 188 requiring none, with
479 positive and 2,521 negative scene--task labels.
We evaluate assessment triggering, evidence acquisition,
and assessment completion. Suffixes $\mu$ and M denote micro-
and macro-averaging, respectively; SC alone denotes SC-$\mu$.

\paragraph{Assessment triggering.}
For scene $i$ and assessment $k$, let $y_{ik}\in\{0,1\}$
denote the reference initiation label and
$\widehat y_{ik}\in\{0,1\}$ the predicted decision.
Micro-F1 pools all 3,000 scene--task decisions; Macro-F1
averages six task-specific F1 scores. Recall is computed
from reference-positive tasks, and the false-positive rate
(FPR) is $\mathrm{FP}/(\mathrm{FP}+\mathrm{TN})$ over the
2,521 negative scene--task labels, where FP and TN denote false
positives and true negatives. FPR is thus a task-level
metric rather than a scene-level false-start rate.

\paragraph{Evidence acquisition (KS).}
Knowledge sufficiency (KS) measures evidence acquisition.
For each reference-positive pair $(i,k)$, let $S_{ik}=1$
when execution retrieves sufficient evidence for the
assessment at its required scope, and $0$ otherwise.
Missed initiations and unsuccessful retrievals receive zero.
With $N=479$ positive scene--task pairs,
\begin{equation}
\mathrm{KS}=\frac{1}{N}\sum_{(i,k):y_{ik}=1}S_{ik}.
\label{eq:ks}
\end{equation}
For \mater{}, $\mathrm{KS}=344/479=71.82\%$.

\Needspace{10\baselineskip}
\paragraph{Scene-level Final and ELH.}
Let $T_i^+$ denote the reference-positive assessments
for scene $i$, let $c_{ik}$ indicate a reviewed,
evidence-supported core answer for task $k$, and let
$z_i$ indicate a correct stop on a scene with no warranted
assessment. The scene and aggregate Final scores are
\begin{equation}
\begin{aligned}
&f_i =
\begin{cases}
\displaystyle \frac{1}{|T_i^+|}\sum_{k\in T_i^+}c_{ik},
& |T_i^+|>0,\\
z_i,
& |T_i^+|=0,
\end{cases}\\[3pt]
&\mathrm{Final}=\frac{1}{500}\sum_{i=1}^{500}f_i.
\end{aligned}
\label{eq:final}
\end{equation}
For executor-only controls, $z_i$ instead indicates an
accepted no-impact/no-action Final without a conflicting
positive-impact claim. A generic inability to assess does
not qualify. Missing Finals, omitted tasks, invalid outputs,
and unresolved technical failures receive zero credit.
Each scene contributes equally, including multi-assessment scenes.

Evidence-limited handling (ELH) uses the same scene-level
aggregation, with $c_{ik}$ replaced by a judgment that accepts
an evidence-supported full finding, supported partial finding,
or justified uncertainty under the predefined limited-evidence
criteria. The no-assessment stopping rule remains unchanged.
\begin{table}[H]
\centering
\caption{\textbf{Decomposition of all-scene outcomes.} Positive-only columns average 312 positive scenes; correct no-action outcomes count among 188 negative scenes. Final and ELH weight these groups by 312/500 and 188/500.}
\label{tab:final500_breakdown}
\MiDATableFont
\renewcommand{\arraystretch}{0.9}
\begin{tabular}{@{}lccc@{}}\toprule
Method & Positive Final (\%) & Positive ELH (\%) & Correct no-action / 188\\\midrule
Qwen3-VL-235B (no trigger) & 8.49 & 10.31 & 63\\
GPT-5.4 (no trigger) & 12.02 & 20.51 & 54\\
Claude Sonnet 5.5 & 50.21 & 60.15 & 145\\
GPT-5.6-Sol & 29.49 & 40.76 & 120\\
Gemini 3 Flash & 17.90 & 24.84 & 167\\
GPT-5.4 (rerun) & 7.21 & 16.35 & 153\\
Qwen3.5-4B (untrained) & 3.69 & 5.88 & 162\\
Qwen3-VL-235B & 5.82 & 7.26 & 162\\
Gemma 4 26B A4B & 2.72 & 5.72 & 187\\
MiMo-V2.5 & 16.72 & 22.17 & 169\\
MiniMax M3.1 Flash & 15.54 & 18.96 & 128\\
DeepSeek-V4.1-Flash & 26.71 & 35.20 & 174\\
Step 3.7 Flash & 27.19 & 32.91 & 144\\
GLM-4.6V & 16.08 & 17.52 & 143\\
MATER & 75.16 & 81.20 & 179\\
\bottomrule\end{tabular}\end{table}

Table~\ref{tab:final500_breakdown} separates assessment coverage
on positive scenes from correct stopping on no-assessment scenes.
\mater{} attains 75.16\% positive-scene Final and correctly stops
on 179 of 188 no-assessment scenes. The overall Final score
weights the two scene groups by their respective sizes.

\paragraph{Strict supported completion (SC).}
Let $K_{ik}=1$ when a reference-positive assessment
receives an evidence-supported report. SC requires selection,
sufficient evidence, and a supported finding:
\begin{equation}
 \mathrm{SC}_{\mu}=\frac{1}{N}
 \sum_{(i,k):y_{ik}=1}\widehat y_{ik}\,S_{ik}\,K_{ik},
 \qquad N=479.
 \label{eq:completion}
\end{equation}
Macro-SC (SC-M) averages per-type completion rates across
the six assessment types. For \mater{}, SC-$\mu$ is
$316/479=65.97\%$, and SC-M is $57.87\%$.
For executor-only controls, the selection factor is one
because each scene enters execution.

\paragraph{AI-assisted content review and deterministic scoring.}
We use GPT-6.1-Sol for AI-assisted content review,
assessing each task's final report against the recorded
tool returns. Final accepts only evidence-supported
answers to core assessment questions. For predefined
evidence-limited cases, ELH also accepts supported partial
findings or justified uncertainty. SC combines the reviewed
report-support judgment with recorded task selection and
step-level evidence sufficiency. Native scene geometry describes
scene conditions; tool returns delimit reportable claims
(e.g., road--water overlap alone does not prove impassability).
The task-level judgments and execution traces are stored.
Given these fixed records, scripts compute Final and ELH across
500 scenes, including correct stops, and SC across 479 positive
tasks deterministically using Eqs.~\eqref{eq:final}--\eqref{eq:completion}.
A new AI review pass may change individual judgments.

\paragraph{Human validation of AI-assisted judgments.}
We further validate the AI-assisted evidence-support judgments
through an independent human review of 100 scene--task reports.
Each report is assessed against the recorded tool evidence
and predefined task-specific reporting criteria. Human and
AI-assisted judgments agree on 96 of the 100 reports (96\%),
providing an additional reliability check for the
evidence-support evaluation.

\Needspace{20\baselineskip}
\section{Additional Controls}
\label{app:controls}

\subsection{Selector--Executor and Selection-Interface Controls}
\label{app:ablation}
\begingroup
\setlength{\intextsep}{4pt}

\begin{table}[H]
\centering
\caption{\textbf{Selector--executor component analysis on 500 evaluation scenes.} The generative Qwen3.5-4B and structured Intern-Decision-4B selectors are paired with the Qwen3.5-4B executor before or after trajectory SFT. Scores are in \%; Final and ELH are scene averages, and SC uses positive scene--task pairs. Best results are in \textbf{bold}.}
\label{tab:component_ablation_full}
\MiDATableFont
\setlength{\tabcolsep}{9pt}
\renewcommand{\arraystretch}{0.9}
\begin{tabular}{@{}llccccc@{}}
\toprule
\multicolumn{2}{c}{\textbf{Components}} & \multicolumn{2}{c}{\textbf{Process diagnostics}} & \multicolumn{3}{c}{\textbf{Assessment completion}} \\
\cmidrule(lr){1-2}\cmidrule(lr){3-4}\cmidrule(l){5-7}
\textbf{Selector} & \textbf{Executor} & \textbf{F1-M} $\uparrow$ & \textbf{KS} $\uparrow$ & \textbf{Final} $\uparrow$ & \textbf{ELH} $\uparrow$ & \textbf{SC} $\uparrow$ \\
\midrule
Generative (base) & Base & 39.47 & 25.47 & 34.70 & 36.07 & 4.18 \\
Structured (LoRA) & Base & \textbf{85.22} & \textbf{74.74} & 47.83 & 51.87 & 18.16 \\
Generative (base) & SFT  & 39.47 & 23.80 & 42.50 & 46.50 & 17.33 \\
\textbf{Structured (LoRA)} & \textbf{SFT} & \textbf{85.22} & 71.82 & \textbf{82.70} & \textbf{86.47} & \textbf{65.97} \\
\bottomrule
\end{tabular}

\end{table}

Table~\ref{tab:component_ablation_full} pairs an unadapted
generative Qwen3.5-4B selector and a LoRA-adapted structured
Intern-Decision-4B selector with the same Qwen3.5-4B executor,
before and after trajectory SFT. With the structured selector
fixed, executor SFT increases SC from 18.16\% to 65.97\%.
The two selectors differ in both backbone and decision
interface, while the executor comparison holds each
selector configuration fixed.

\begin{table}[H]
\centering
\caption{\textbf{Ablation of assessment-selection interfaces.}
Within each initialization, interfaces use the same training scenes
and a fixed executor. Step sufficiency is evaluated over 479
warranted assessments. All scores are percentages except latency,
which reports the median per-scene time in ms (batch size one).
Bold indicates the best result within each initialization.
For the Intern-Decision-4B comparison, we re-score MATER's
original execution traces alongside the Generative JSON baseline.}
\label{tab:interface_ablation_full}
\MiDATableFont
\setlength{\tabcolsep}{4pt}
\renewcommand{\arraystretch}{0.9}
\begin{tabular*}{\textwidth}{@{\extracolsep{\fill}}llccccccc@{}}
\toprule
& & \multicolumn{2}{c}{\textbf{Assessment triggering}}
& \multicolumn{4}{c}{\textbf{Assessment execution}}
& \textbf{Efficiency} \\
\cmidrule(lr){3-4}\cmidrule(lr){5-8}\cmidrule(l){9-9}
\textbf{Init.} & \textbf{Interface} & \textbf{F1-M} $\uparrow$ & \textbf{FPR} $\downarrow$ & \textbf{Step suff.} $\uparrow$ & \textbf{Final} $\uparrow$ & \textbf{ELH} $\uparrow$ & \textbf{SC} $\uparrow$ & \textbf{Latency} $\downarrow$ \\
\midrule
 & Task List & 76.31 & \textbf{2.74} & 48.43 & 58.07 & 61.80 & 43.84 & 950 \\
Qwen3.5-4B & Generative JSON & 78.25 & 3.73 & 55.32 & 58.13 & 62.20 & 49.48 & 4,538 \\
 & Typed Decision & \textbf{78.75} & 2.94 & \textbf{58.46} & \textbf{63.60} & \textbf{67.90} & \textbf{52.40} & \textbf{737} \\
\midrule
\multirow{2}{*}{Intern-Decision-4B} & Generative JSON & 82.91 & \textbf{1.63} & 66.81 & 78.27 & 81.30 & 62.42 & 4,614 \\
 & Typed Decision & \textbf{85.22} & 2.62 & \textbf{71.82} & \textbf{82.70} & \textbf{86.47} & \textbf{65.97} & \textbf{514} \\
\bottomrule
\end{tabular*}

\end{table}

Table~\ref{tab:interface_ablation_full} provides the additional
step-sufficiency, Final, and ELH results for each initialization.
Relative to Generative JSON, Typed Decision on Qwen3.5-4B
improves step sufficiency from 55.32\% to 58.46\%, Final from
58.13\% to 63.60\%, and ELH from 62.20\% to 67.90\%.
On Intern-Decision-4B, the corresponding scores increase from
66.81\% to 71.82\%, 78.27\% to 82.70\%, and 81.30\% to
86.47\%. In both groups, Typed Decision also achieves higher
Trigger Macro-F1 and SC with lower median latency than Generative
JSON. The FPR tradeoff differs: Qwen3.5-4B Task List yields the
lowest FPR in its group (2.74\%), whereas Intern-Decision-4B
Generative JSON yields the lowest FPR in its group (1.63\%).
The improvements therefore concern within-initialization
selection, execution outcomes, and efficiency, rather than
uniformly better false-positive control.

\begin{figure}[H]
\centering
\includegraphics[width=\linewidth]{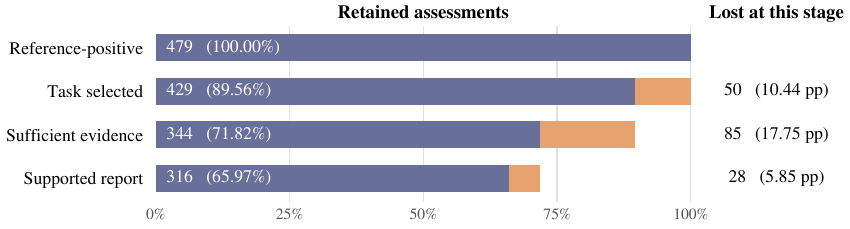}
\caption{\textbf{Where warranted assessments are lost.}
Among the 479 reference-positive assessments in the
evaluation set, each unsuccessful assessment is counted
at its first failed stage.
Orange bars show the losses at each stage in percentage
points (pp) relative to all 479 assessments.
The remaining 316 assessments pass all three stages,
yielding \mater{}'s 65.97\% micro SC under the original
benchmark review (Table~\ref{tab:model_comparison}).}
\label{fig:stage_loss}
\end{figure}
\endgroup

\clearpage
\section{Worked Examples of Assessment Execution}
\label{app:worked_examples}
\begin{figure}[H]
\centering
\includegraphics[width=1\linewidth,height=.801\textheight,keepaspectratio]{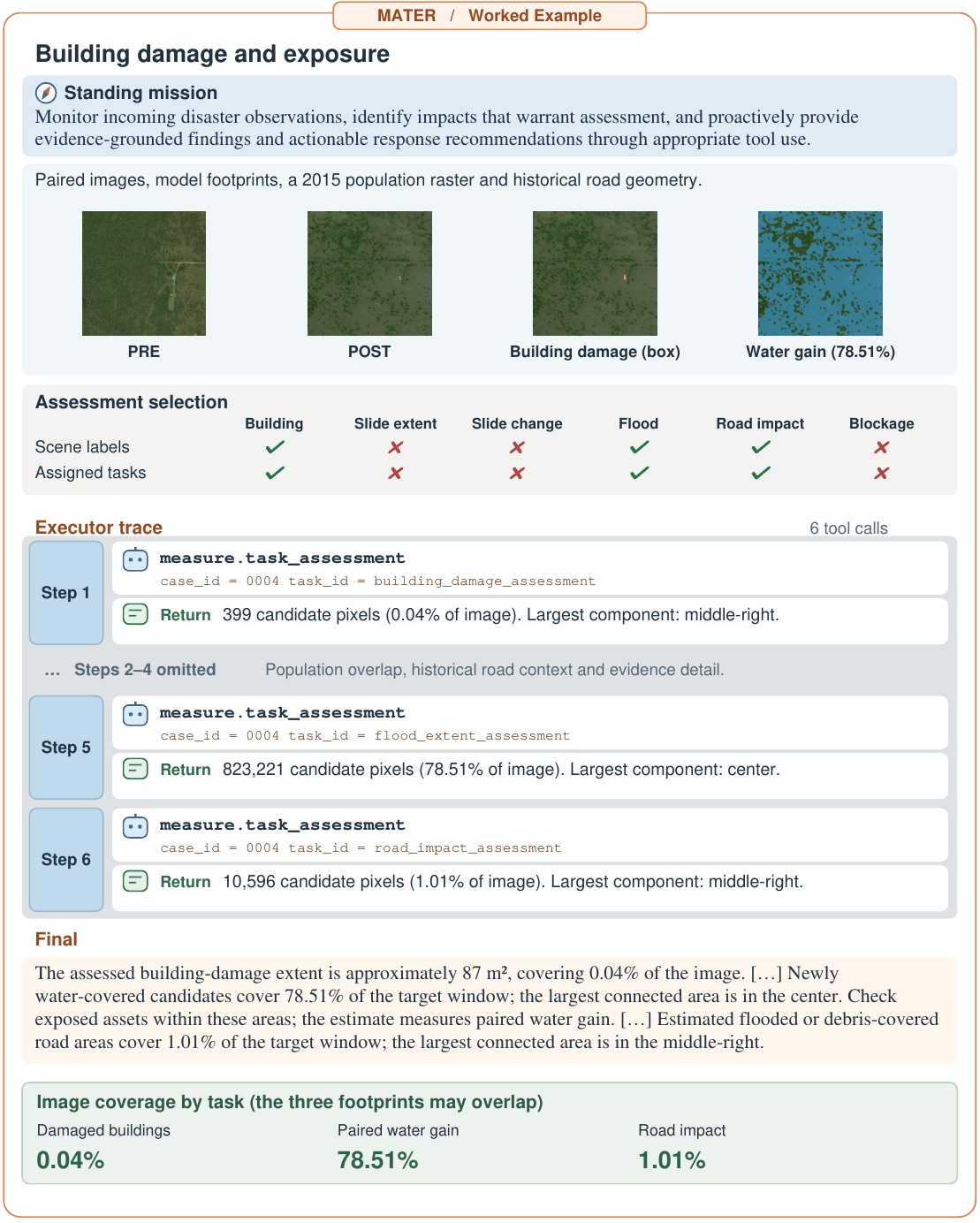}
\caption{\textbf{Building damage and exposure.}
Paired images yield three footprint estimates, which may overlap.
All reported percentages use the full image area as the denominator.}

\label{fig:worked_building}
\end{figure}

\begin{figure}[H]
\centering
\makebox[\linewidth][c]{\includegraphics[width=1.05\linewidth,height=.915\textheight,keepaspectratio]{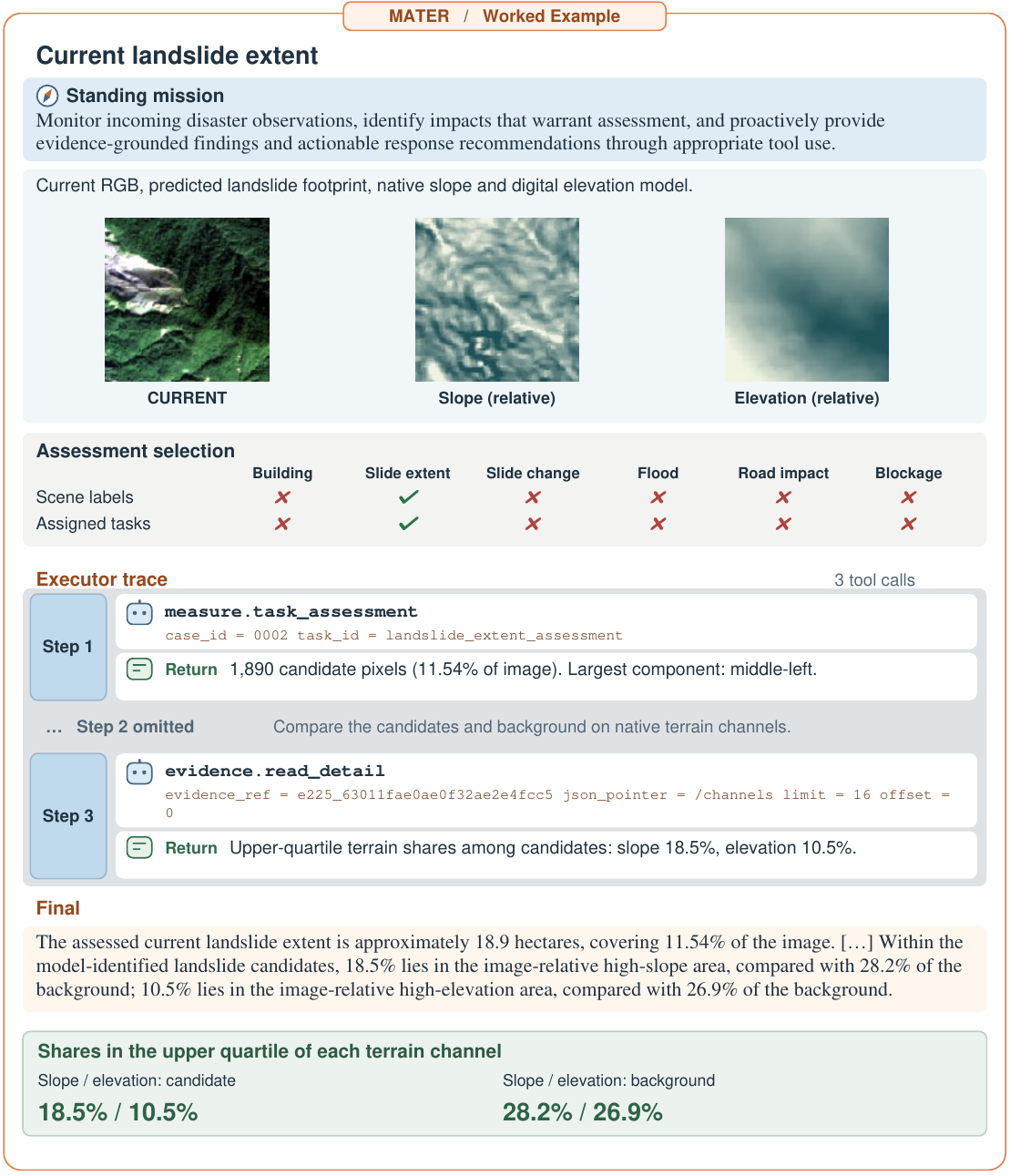}}
\caption{\textbf{Current landslide extent.}
Slope and elevation rasters provide terrain context for the candidate footprint.
The reported shares apply the same scene-relative threshold to candidate and background pixels within each channel.}
\label{fig:worked_terrain}
\end{figure}

\begin{figure}[H]
\centering
\makebox[\linewidth][c]{\includegraphics[width=1.05\linewidth,height=.915\textheight,keepaspectratio]{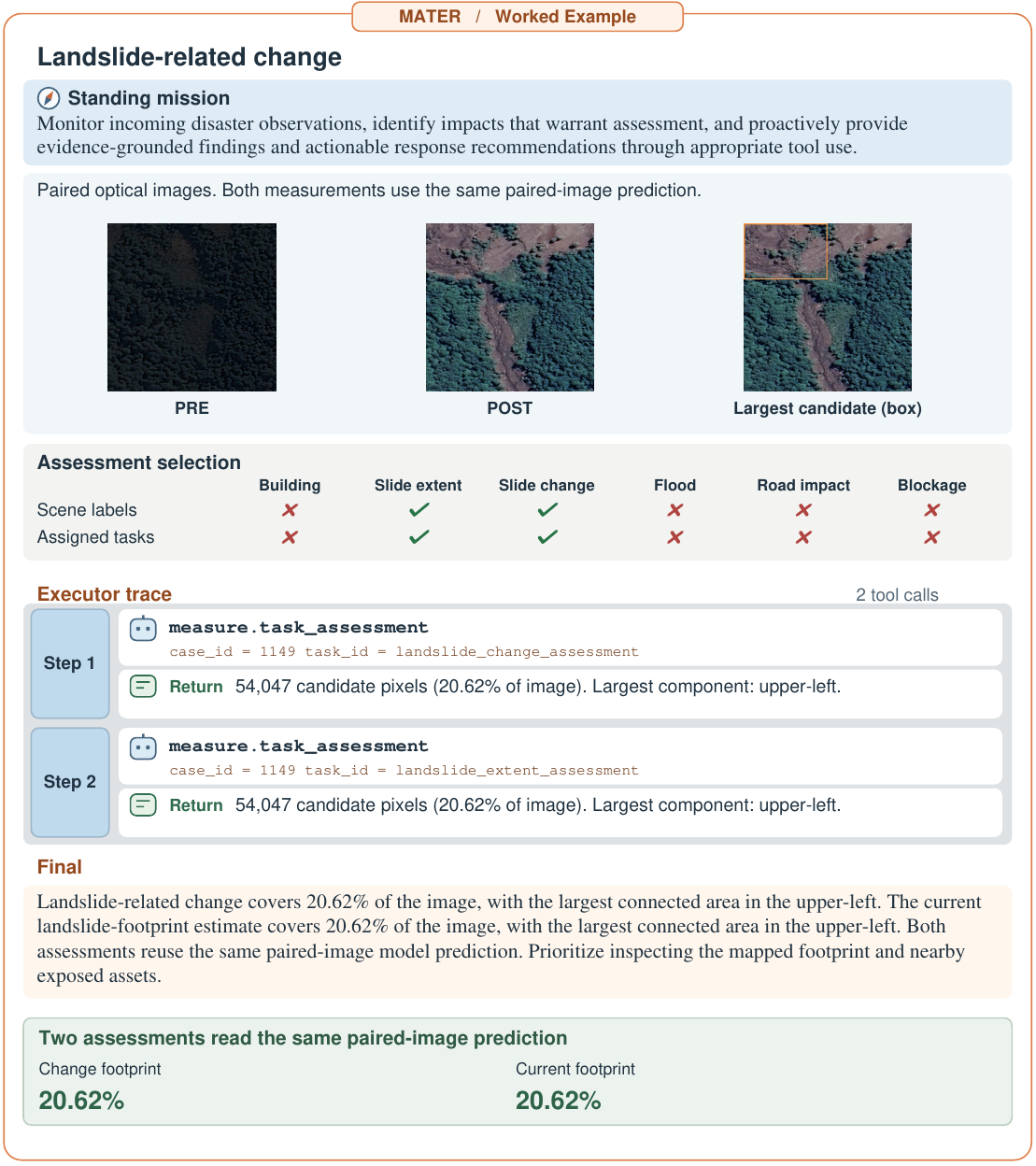}}
\caption{\textbf{Landslide-related change.}
The change and current-extent assessments reuse the same paired-image prediction, resulting in identical coverage estimates.}

\label{fig:worked_change}
\end{figure}

\begin{figure}[H]
\centering
\makebox[\linewidth][c]{\includegraphics[width=1.05\linewidth,height=.915\textheight,keepaspectratio]{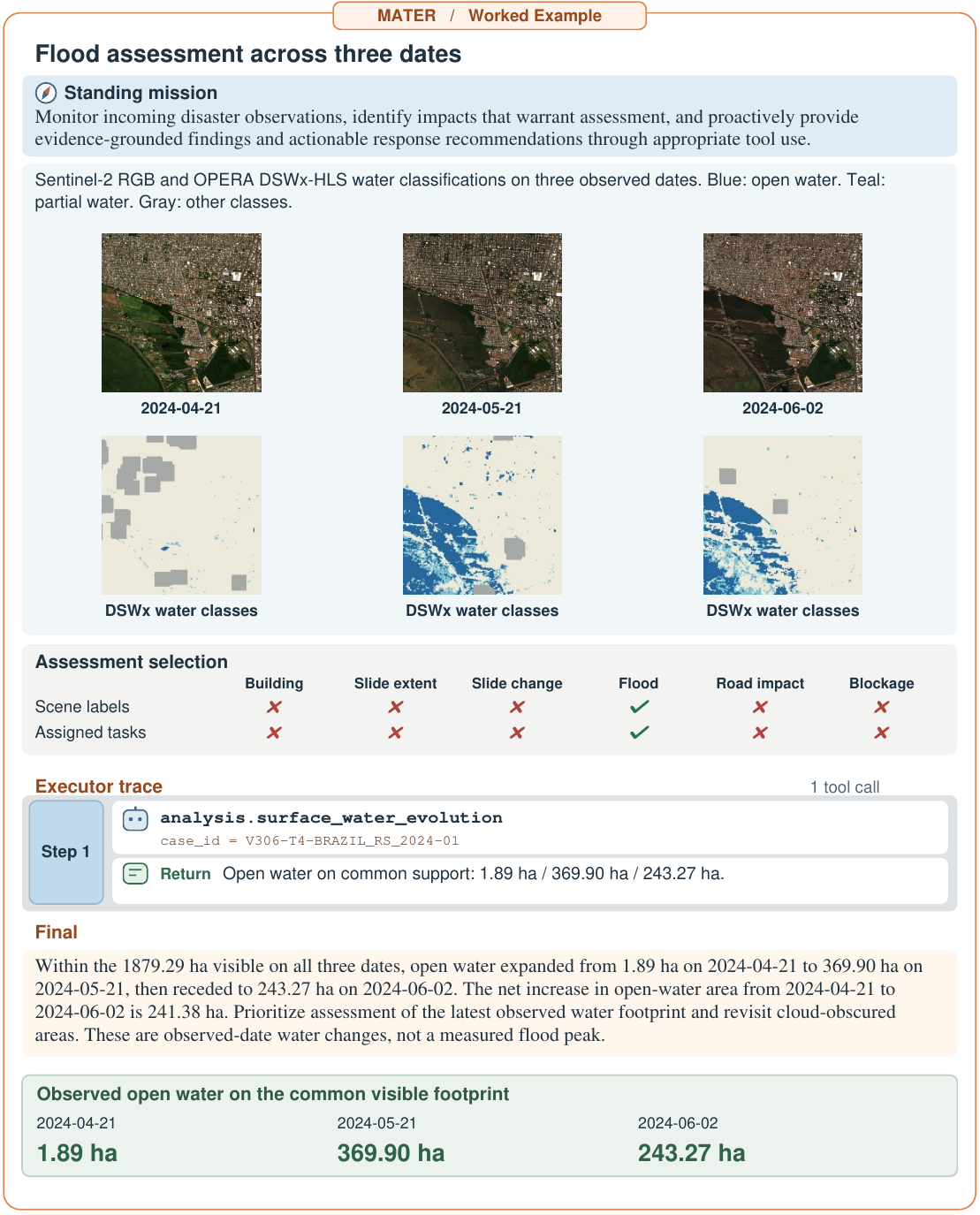}}
\caption{\textbf{Flood assessment across three dates.}
Water area is measured within the footprint common to all three observations, enabling consistent comparison of expansion and recession.}

\label{fig:worked_flood}
\end{figure}

\begin{figure}[H]
\centering
\makebox[\linewidth][c]{\includegraphics[width=1.05\linewidth,height=.915\textheight,keepaspectratio]{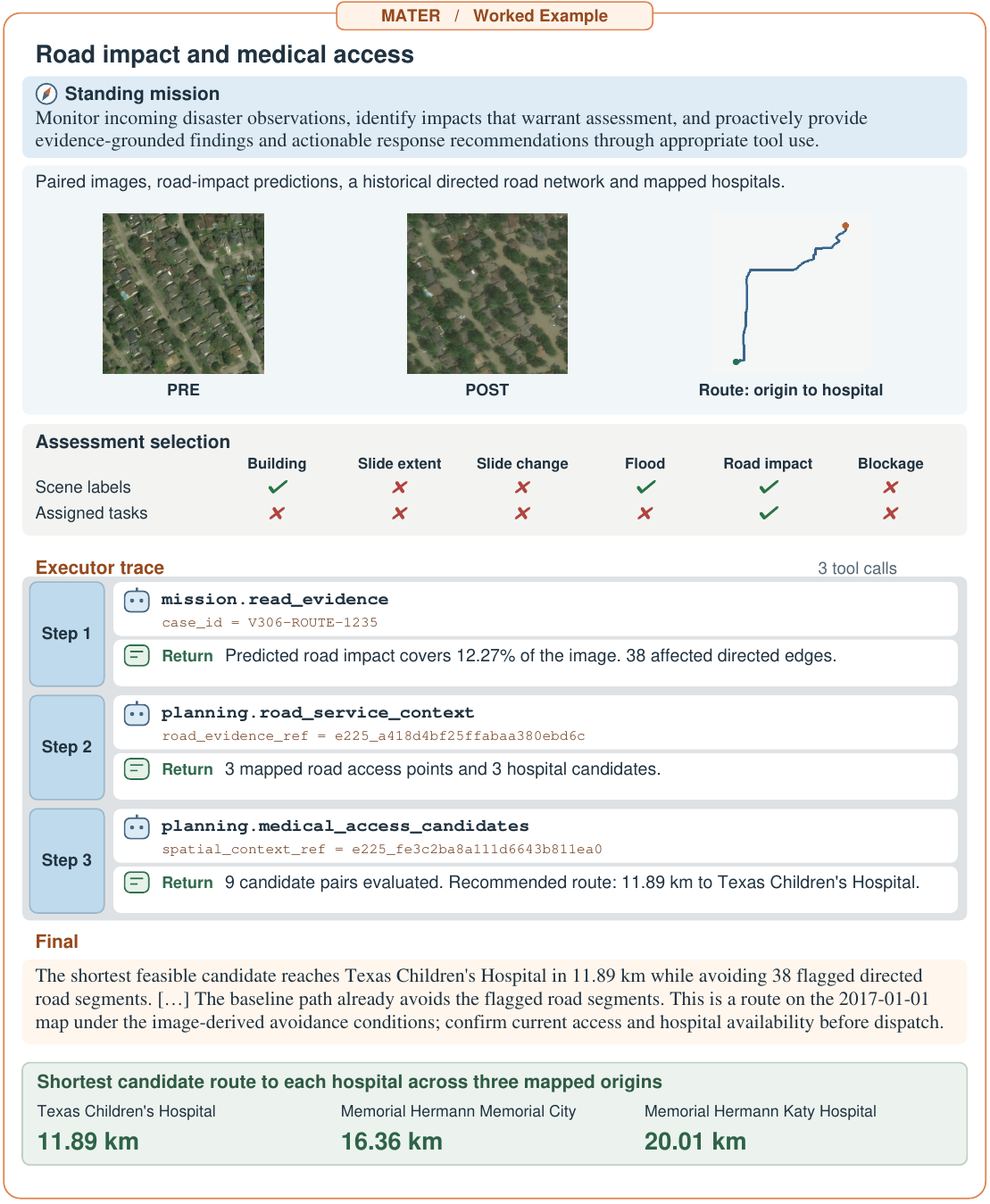}}
\caption{\textbf{Road impact and medical access.}
The road-impact assessment evaluates nine origin--hospital pairs using the historical road network.
The recommended route is conditional on the mapped connections and flagged road segments.}

\label{fig:worked_route}
\end{figure}

\begin{figure}[H]
\centering
\makebox[\linewidth][c]{\includegraphics[width=1.05\linewidth,height=.915\textheight,keepaspectratio]{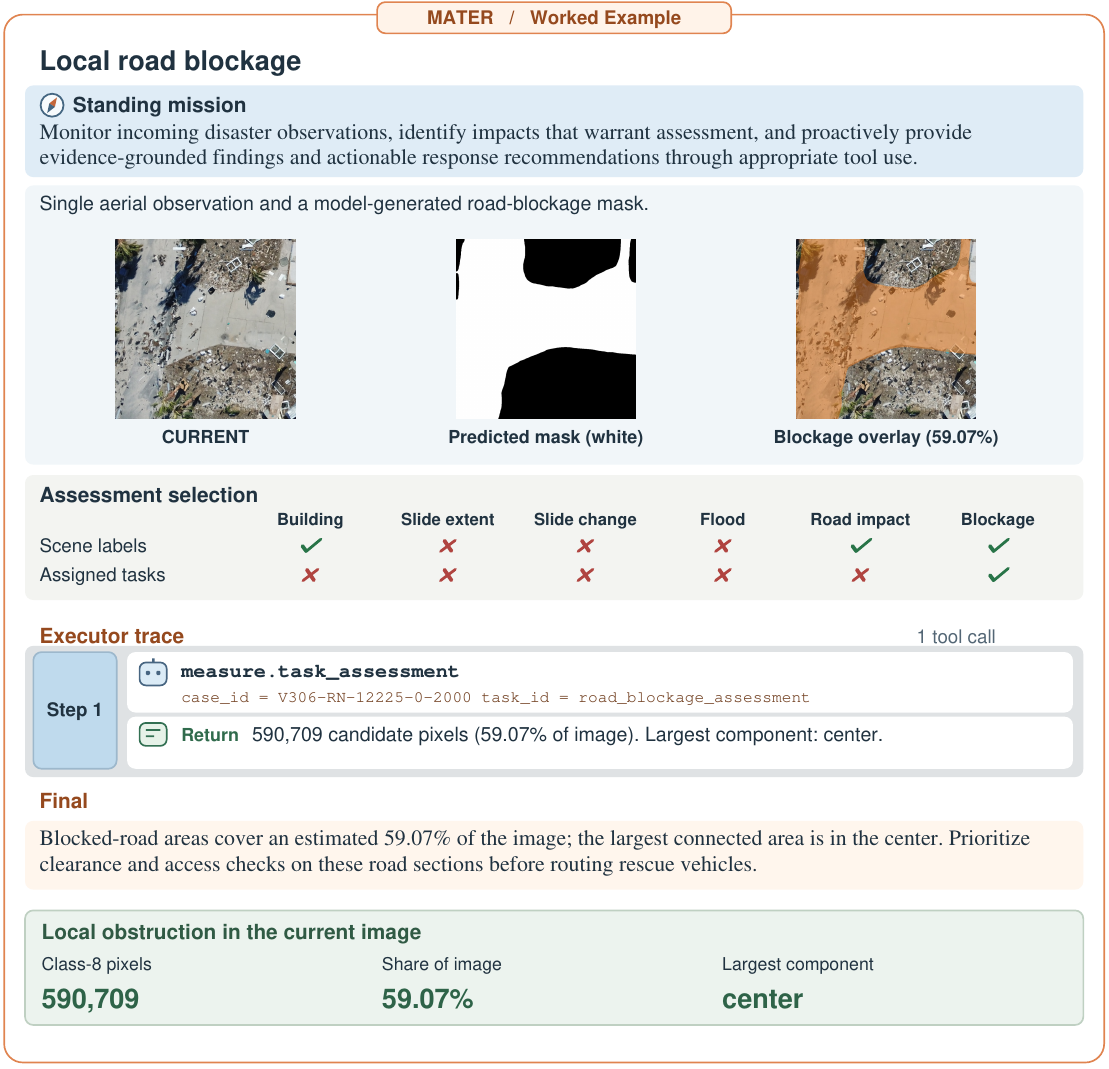}}
\caption{\textbf{Local road blockage.}
The orange overlay indicates predicted blocked-road pixels.
The report identifies the largest connected region for a local clearance check.}

\label{fig:worked_block}
\end{figure}

\begin{figure}[H]
\centering
\makebox[\linewidth][c]{\includegraphics[width=1.05\linewidth,height=.915\textheight,keepaspectratio]{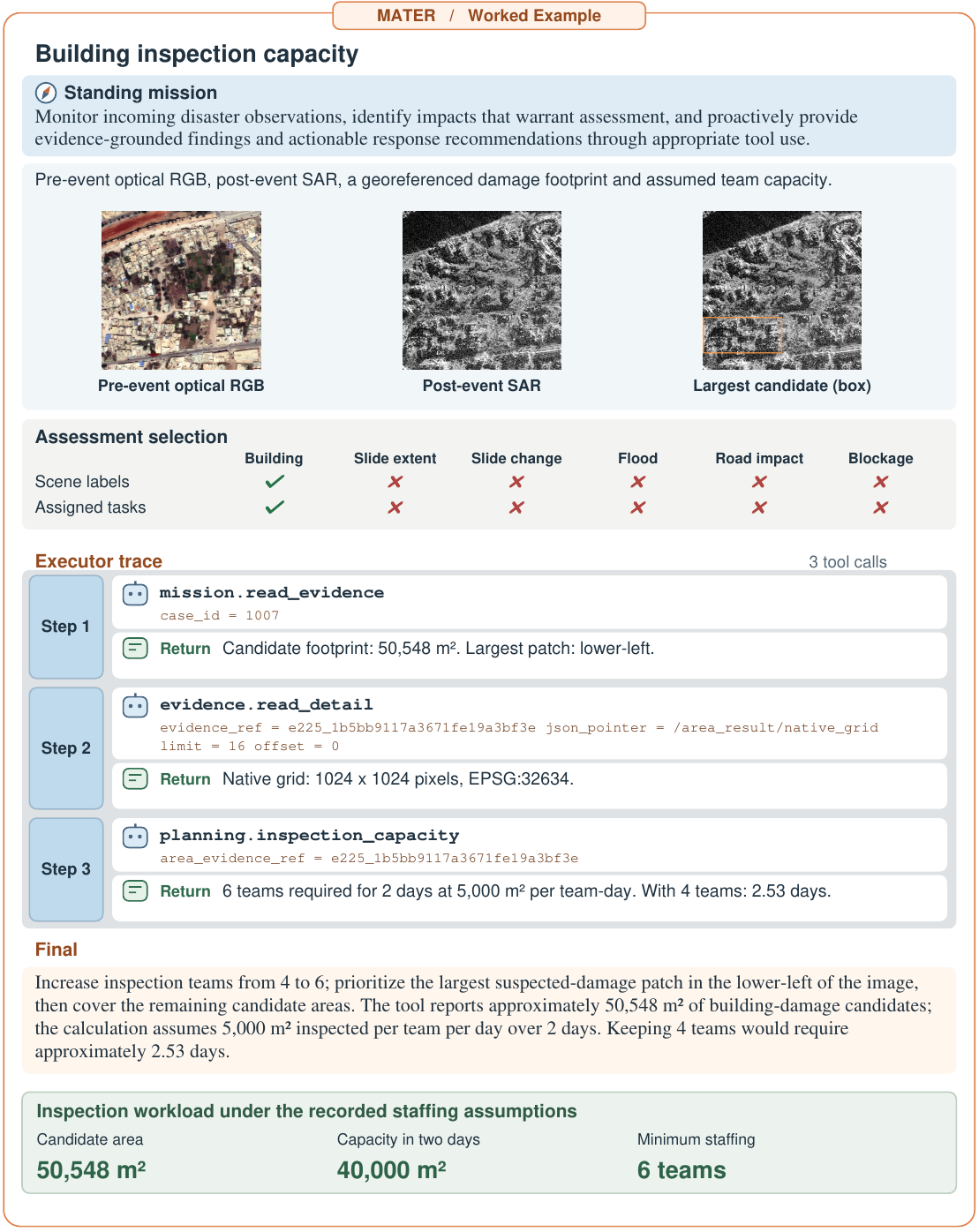}}
\caption{\textbf{Building inspection capacity.}
Pre-event optical and post-event SAR images support a candidate building-damage footprint.
The executor estimates staffing requirements from the affected area, assumed coverage rate, and deadline.}

\label{fig:worked_teams}
\end{figure}

Figures~\ref{fig:worked_building}--\ref{fig:worked_teams} illustrate seven assessment-execution cases. In each panel, the first row of check marks identifies all warranted assessments in the scene, while the second row indicates the tasks supplied to the executor. The trace shows the tool arguments and returned evidence used to produce the final report. Ellipses indicate omitted passages.

\clearpage

\clearpage

\clearpage

\clearpage

\clearpage

\clearpage

\clearpage
\subsection{Autonomous MATER Episodes}
\label{app:autonomous_episodes}
\begin{figure}[H]
\centering
\makebox[\linewidth][c]{\includegraphics[width=1\linewidth,height=.26\textheight,keepaspectratio]{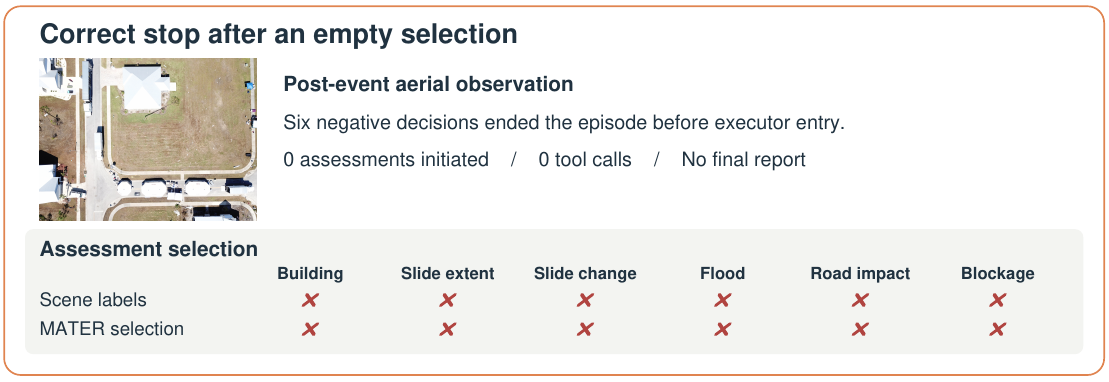}}
\caption{\textbf{Correct stopping on a RescueNet scene.} All six reference labels are negative. MATER selected the empty set and stopped before calling a tool or generating a report. The scene Final Score is 100\% for correct stopping. No assessment report was produced or graded.}
\label{fig:autonomous_stop}
\end{figure}

Figures~\ref{fig:autonomous_success} and~\ref{fig:autonomous_stop} show the trained selector and executor under the shared standing mission. The selector predicted all six decisions from the delivered observation. We display the scene labels alongside those predictions for evaluation. The executor received the predicted tasks when the selection was nonempty. Figure~\ref{fig:autonomous_success} pairs a three-task scene with a second scene in which one assessment requires a GIS comparison and a subsequent evidence lookup. 

\begin{figure}[H]
\centering
\makebox[\linewidth][c]{\includegraphics[width=1\linewidth,height=.76\textheight,keepaspectratio]{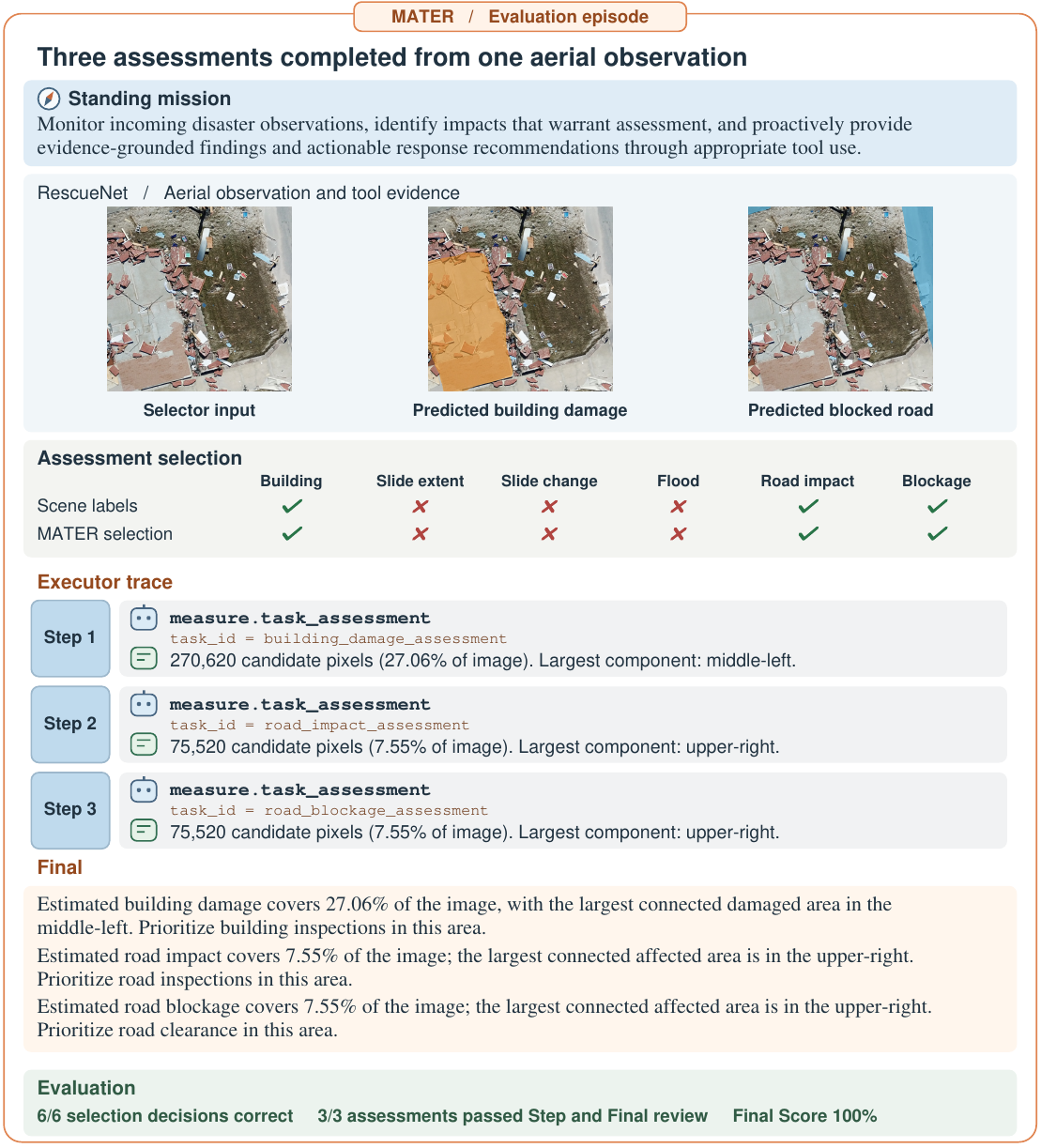}}
\caption{\textbf{Autonomous execution on two evaluation scenes. (a) Multiple assessments on RescueNet.} The selector initiated building damage, road impact, and local road blockage. The executor measured each task and reported its extent and location. Both road measurements use the same predicted blocked-road pixels. All three assessments passed the evidence and report checks.}
\label{fig:autonomous_success}
\end{figure}

\clearpage
\begin{figure}[H]
\ContinuedFloat
\centering
\makebox[\linewidth][c]{\includegraphics[width=1\linewidth,height=.52\textheight,keepaspectratio]{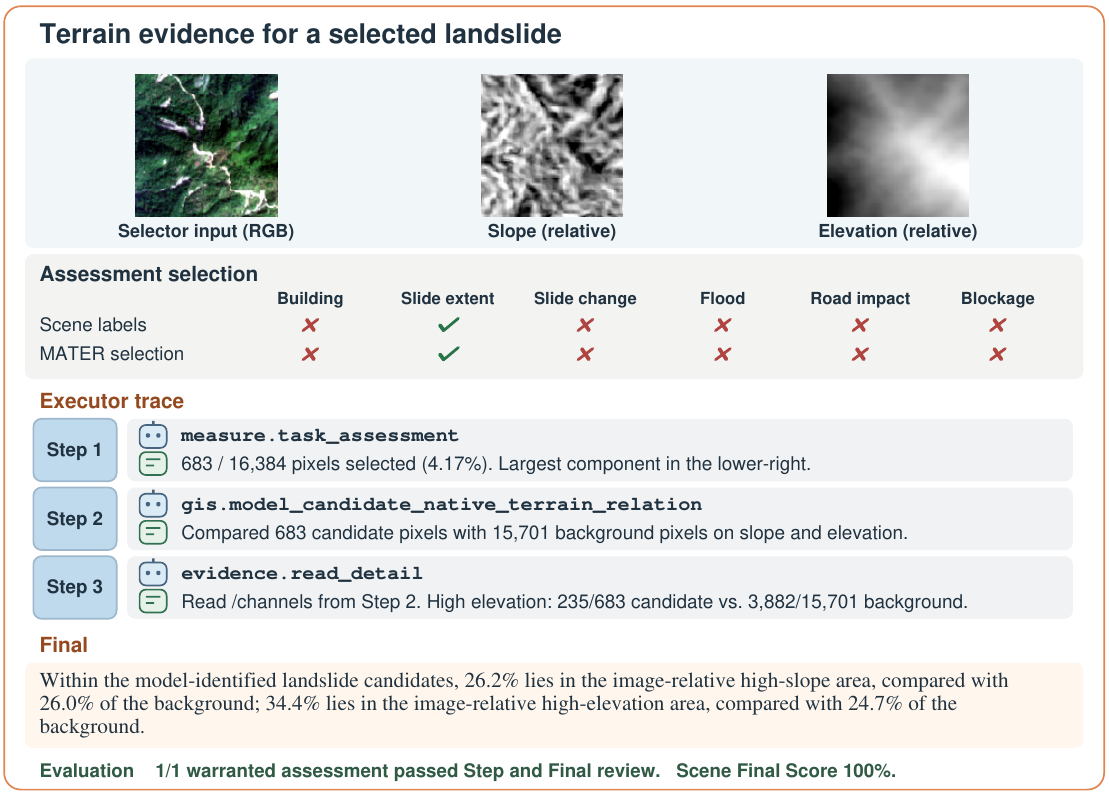}}
\caption[]{\textbf{(b) Terrain evidence for a landslide in Landslide4Sense.} The selector saw the RGB image. The executor measured the candidate footprint, compared its slope and elevation with the surrounding pixels, and read the channel statistics from the GIS result. The two terrain views show the source layers used by the GIS tool.}
\end{figure}

\clearpage
\section{Failure Cases}
\label{app:failure_cases}
\begin{figure}[H]
\centering
\includegraphics[width=1\linewidth,height=.79\textheight,keepaspectratio]{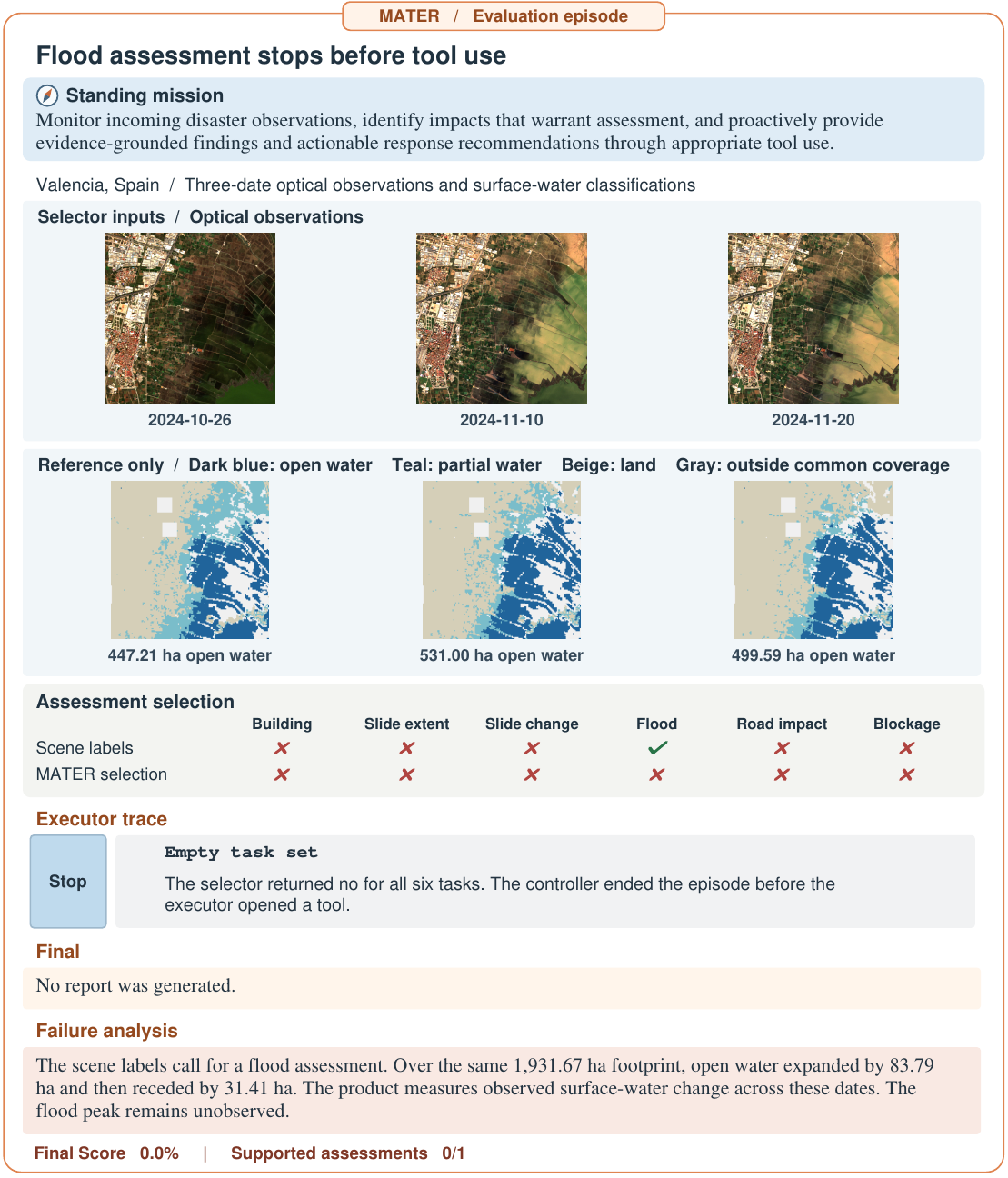}
\caption{\textbf{Missed initiation across three dates.}
The selector receives three optical images but triggers no assessments.
The water-classification maps provide product-derived reference information over the footprint common to all three dates.}
\label{fig:failure_valencia}
\end{figure}

\begin{figure}[H]
\centering
\includegraphics[width=1\linewidth,height=.916\textheight,keepaspectratio]{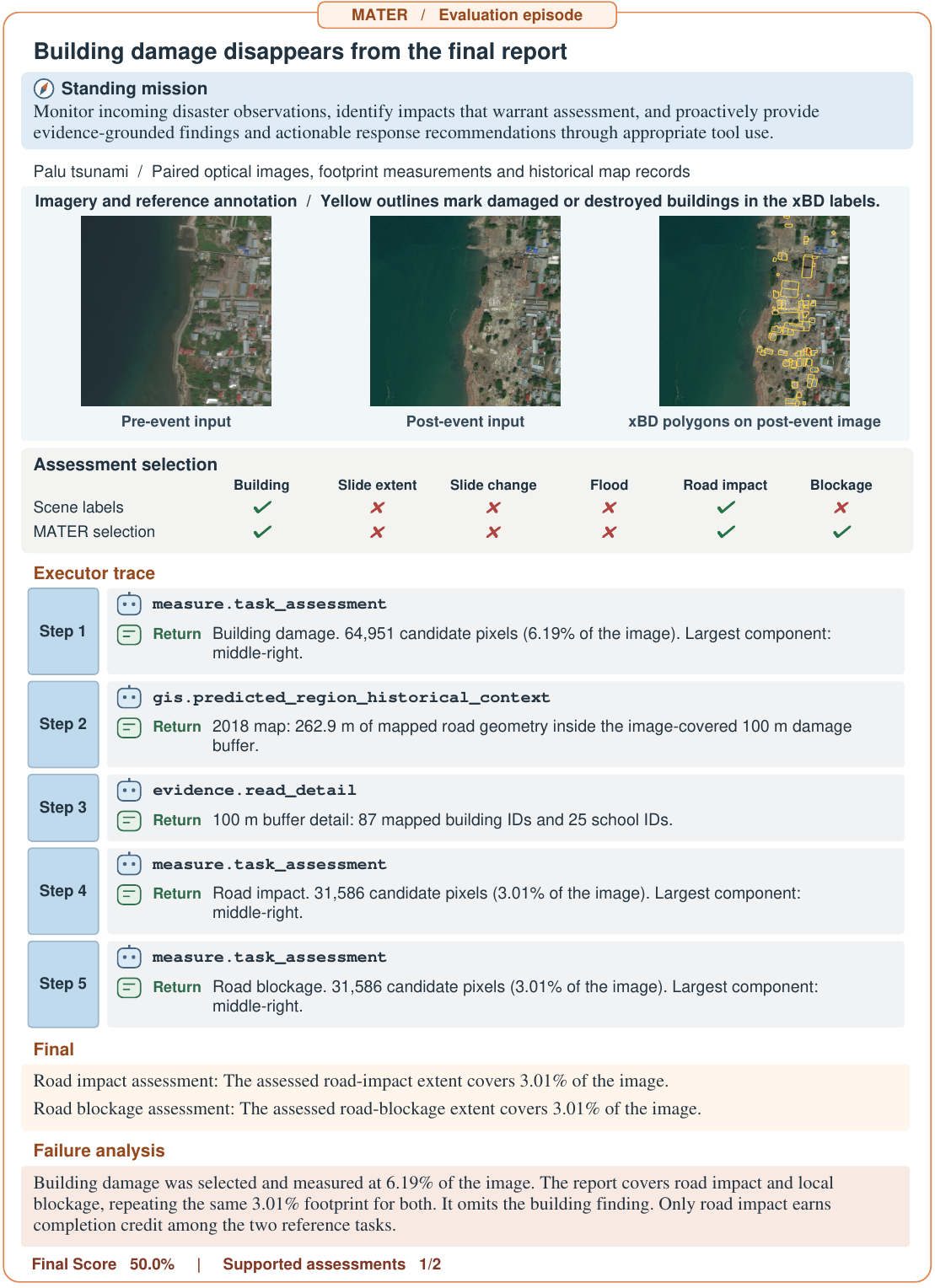}
\caption{\textbf{Measured damage omitted from the report.}
The executor retrieves a building-damage measurement and historical map records, yet both report paragraphs discuss the same road footprint instead of the building-damage result.
Yellow building outlines are source annotations shown for comparison.}
\label{fig:failure_palu}
\end{figure}

\begin{figure}[H]
\centering
\makebox[\linewidth][c]{\includegraphics[width=1.05\linewidth,height=.912\textheight,keepaspectratio]{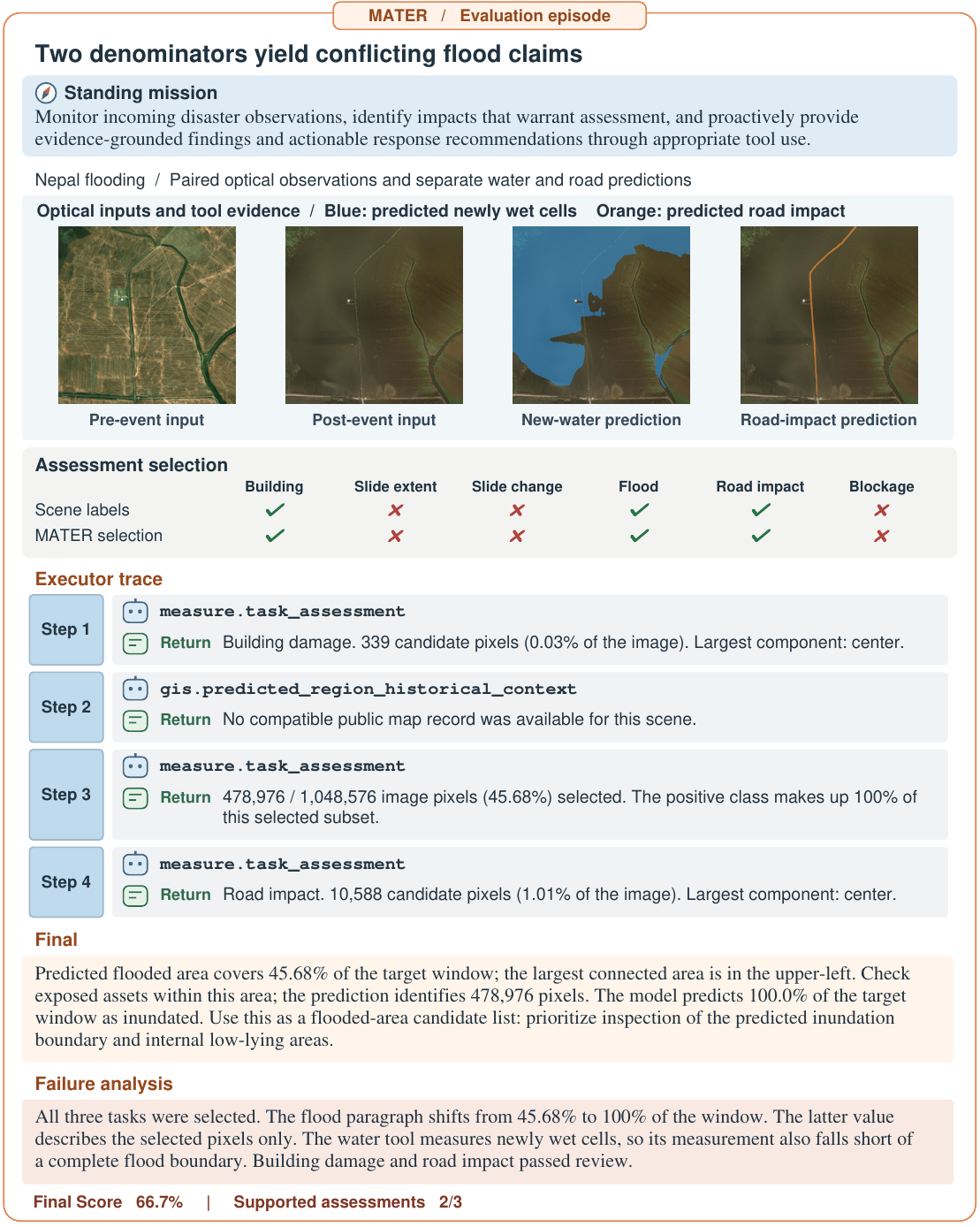}}
\caption{\textbf{A flood claim exceeds the evidence.}
Selected water pixels cover 45.68\% of the image, but the executor reports 100\% inundation by treating a within-selection proportion as image-wide coverage.
Blue and orange overlays visualize the specialist predictions underlying the tool outputs.}
\label{fig:failure_nepal}
\end{figure}

Figures~\ref{fig:failure_valencia}--\ref{fig:failure_nepal} illustrate three failure modes of the trained \mater{} system during evaluation. Each case compares the reference assessment labels with the selector predictions and, where available, presents the recorded tool calls and excerpts from the final report. We distinguish the observations available to the selector, the evidence returned by tools, and the reference layers used only for retrospective analysis.

\clearpage

\clearpage

\end{document}